# VesselGDA: Hierarchical Structural Adaptation with Graph-Based Topology Reasoning for Source-Free Cross-Domain Vessel Segmentation

Haokun Li[1], Kaihan Yang[1], Haozhong Sun[1], Xiaoqi Lin[1], Diantong Xie[1], Rui Li[1], Yan Li[1], Pengzhou Kang[1], Yongchang Yin[1], Ziqiao Lei[2], Xiaoming Liu[2] and Huijun Chen[1]

[1]Center for Biomedical Imaging Research, School of Biomedical Engineering, Tsinghua Medicine, Tsinghua University, Beijing, China

[2]Department of Radiology, Union Hospital, Tongji Medical College, Huazhong University of Science and Technology, Wuhan, China

Xiaoming Liu (xiaoming_liu@hust.edu.cn) and Huijun Chen (chenhj_cbir@mail.tsinghua.edu.cn) are co-corresponding authors.

## Abstract

Accurate vessel segmentation is clinically important but particularly challenging because vascular structures are sparse, hierarchically organized, and topologically connected, requiring preservation of vessel continuity and branch connectivity. Meanwhile, densely annotated target-domain data are often unavailable in clinical applications, motivating source-free adaptation. However, existing approaches are largely designed for generic segmentation and mainly focus on appearance, feature, or pixel-wise adaptation, with limited ability to preserve vessel-specific hierarchical and topological structures under domain shift.

We propose VesselGDA, a hierarchical structure-aware framework for source-free cross-domain vessel segmentation under both Source-Free Unsupervised Domain Adaptation (SFUDA) and strict single-case test-time adaptation (TTA), where uncertainty-aware dense adaptation stabilizes reliable major vessels, while the key Relational Topology Reasoning module constructs a target-specific vessel graph and employs a GNN teacher to reason over connectivity among uncertain vessel candidates, enabling recovery of thin and fragmented branches that are difficult to resolve through pixel-wise adaptation alone; the topology-aware predictions are then distilled into the dense segmentation network for efficient inference.

We evaluate VesselGDA across challenging 2D and 3D adaptation scenarios, including Fundus-to-DSA and TOF-MRA-to-SNAP-MRA adaptation, with additional Fundus-to-Fundus experiments. Under both target-set SFUDA and strict single-case TTA, VesselGDA consistently outperforms representative adaptation methods, demonstrating the effectiveness of its hierarchical structural design across different source-free deployment settings. Ablation and vessel-size-stratified analyses further validate the complementary roles within this hierarchy: uncertainty-aware dense adaptation primarily stabilizes major vascular structures, whereas Relational Topology Reasoning provides substantial gains in thin-vessel recovery and topological preservation by explicitly modeling branch connectivity.

# 1 Introduction

Vascular structures provide clinically important anatomical biomarkers and quantitative imaging phenotypes across a wide range of medical imaging modalities, such as fundus photography, digital subtraction angiography (DSA), computed tomography angiography (CTA), and magnetic resonance angiography (MRA) (Fu et al., 2020; X. Lyu et al., 2022). Accurate vessel segmentation provides the basis for quantitative vascular analysis, such as vessel diameter measurement, vascular density estimation, branching pattern characterization and stenosis assessment, and further vascular topology assessments (Cheng et al., 2023; Mookiah et al., 2021). These measurements are clinically relevant, such as retinal vessel assessment in fundus photography and intracranial artery evaluation in DSA and MRA, where vascular morphology provides important information for downstream diagnostic and quantitative analysis (Goswami et al., 2020; Uniken Venema et al., 2022). However, manual vessel annotation is highly labor-intensive and requires substantial anatomical expertise, particularly for volumetric angiographic images (Guo et al., 2024). Therefore, developing robust automated vessel segmentation methods that can generalize across imaging domains is of considerable practical importance.

Deep learning has achieved remarkable progress in automatic vessel segmentation. However, this only works when training and testing data are drawn from similar distributions. Its performance often degrades substantially under domain shifts (Li et al., 2023). Such shifts may arise from differences in imaging devices, acquisition protocols, contrast mechanisms, image resolution, anatomical coverage, background appearance, and others (Galdran et al., 2022; Hu et al., 2024). For vascular structures, domain-induced degradation is particularly harmful because segmentation errors are often structural rather than merely pixel-wise (Shit et al., 2021). Representative source- and target-domain images and direct-transfer errors are shown in Fig. S1 (Supplementary Material pp. 15), illustrating 2D intra-modality Fundus-to-Fundus, 2D cross-modality and cross-anatomy Fundus-to-DSA, and 3D cross-sequence TOF-MRA-to-SNAP-MRA adaptation.

Cross-domain segmentation can be addressed under different deployment protocols depending on source-data access and target-data availability, which are reviewed in Section 2.1. We focus on source-free adaptation, which is particularly relevant to practical deployment because it does not require access to the original training data while allowing the model to exploit unlabeled target information. Specifically, we consider both Source-Free Unsupervised Domain Adaptation (SFUDA), where an unlabeled target set is available for adaptation, and strict single-case test-time adaptation (TTA), where each target sample is adapted independently at inference time.

However, most cross-domain segmentation methods are task-generic and primarily improve appearance alignment, feature consistency, or dense foreground-background predictions. This formulation is less suitable for vessels, which are sparse, elongated, and hierarchically connected. A small number of local errors can disconnect an entire branch or introduce anatomically implausible components, such that improving pixel-wise vessel likelihood does not necessarily recover a coherent vascular tree. This motivates explicit adaptation of vascular structure and connectivity.

To address this limitation, we formulate cross-domain vessel segmentation as a hierarchical structure adaptation problem. Dense image-space learning is well suited to stabilizing reliable vascular trunks, whereas weak and fragmented branches require relational reasoning over candidate connections. Based on this structural asymmetry, VesselGDA first employs Uncertainty-Aware Structural Learning to establish a robust vascular backbone using tubular priors and local representation regularization. It then performs Relational Topology Reasoning on a target-specific vessel graph and distills connectivity-aware predictions into the dense CNN, enabling recovery of weak branches while retaining efficient dense inference. We evaluate VesselGDA in two main settings. The first is 2D Fundus-to-DSA adaptation, which transfers vessel segmentation from color retinal fundus photographs to grayscale cerebral angiograms and therefore involves simultaneous shifts in imaging modality and anatomical region. The second is 3D TOF-MRA-to-SNAP-MRA adaptation, which transfers intracranial vessel segmentation between MR sequences with different acquisition and vessel-to-background contrast characteristics. Additional Fundus-to-Fundus experiments in the Supplementary Material assess adaptation under intra-modality shifts. Both main settings are evaluated under target-set SFUDA and strict single-case TTA.

The main contributions of this work are summarized as follows:

1. We formulate cross-domain vessel segmentation as a hierarchical structure adaptation problem and propose VesselGDA, which combines vascular trunk stabilization with Relational Topology Reasoning to enable robust adaptation under severe domain shifts.

2. We introduce a graph-based topology reasoning teacher that performs relational reasoning over uncertain vessel candidates and distills connectivity-aware structural knowledge into a dense CNN under noisy source-free target supervision. This topology reasoning distillation improves weak-branch recovery while suppressing structurally implausible responses.

3. We develop an uncertainty-aware structural learning strategy that assigns complementary supervision according to structural reliability, using tubular priors and uncertainty-aware local representation regularization for reliable vessel support.

## 2 Related Works

### *2.1 Cross-Domain Learning for Medical Image Segmentation*

Cross-domain medical image segmentation has been studied under several deployment protocols that differ in target-data availability, model-update permissions, and source-data access.

Domain Generalization (DG) aims to learn representations that remain robust to unseen domains without accessing target-domain data during training or updating the model at deployment. A growing body of vessel-segmentation studies has explored frequency perturbation, style diversification, shape regularization, Hessian-derived geometric cues, and domain-invariant representation learning to improve generalization across datasets (Hu et al., 2024; Liu et al., 2026; J. Lyu et al., 2022). Large pretrained segmentation models provide a complementary form of target-independent generalization by leveraging heterogeneous pretraining and directly performing inference on unseen images (Ma et al., 2024; Wang et al., 2025).

Test-time adaptation (TTA) enables source-free online adaptation using only target samples during inference. Representative approaches include entropy minimization in TENT (Wang et al., 2021), augmentation-based pseudo-label refinement and model stabilization in CoTTA (Wang et al., 2022), similarity-driven adaptation in SicTTA (Wu et al., 2026) ), and test-time style and semantic-shape prompting in PASS (C. Zhang et al., 2025).

Unsupervised Domain Adaptation (UDA) exploits labeled source data together with an unlabeled target set and has been widely studied. Representative strategies include adversarial image or output-space alignment (Tsai et al., 2018), semantic adaptation (Zhou et al., 2021), pseudo-label-based self-training (Feng et al., 2023; L. Liu et al., 2021), disentangled representation learning (Cai et al., 2025; Xie et al., 2022), and structure-aware adaptation (Cui et al., 2021). A few works have adopted UDA to vessel segmentation. As an example, MLAL-PDSF (J. Liu et al., 2024) incorporated multilevel adversarial alignment and pseudo-label-based self-training for UDA of retinal vessel segmentation. However, UDA requires source images and annotations to remain accessible during adaptation. Source-free unsupervised domain adaptation (SFUDA) removes this requirement by adapting a pretrained source model to an unlabeled target domain without accessing source-domain images or annotations. Existing medical image segmentation SFUDA approaches can be broadly grouped into image- and feature-based strategies (W. Li et al., 2025). Image-based methods reduce domain discrepancy through Fourier/style transformation or learnable image filtering, including SFDA-FSM (Yang et al., 2022), FVP (Wang et al., 2023), AIF-SFDA (H. Li et al., 2025) and CLMS (W. Li et al., 2025). Feature-based approaches adapt target representations or predictions through uncertainty-aware or prototype-based pseudo-label selection (Chen et al., 2021; Wu et al., 2023) , pseudo-label refinement (Huai et al., 2023), entropy minimization (Hong et al., 2022), self-supervision (Vibashan et al., 2024), or regulated self-training (T. Zhang et al., 2025). Batch-normalization recalibration provides another source-free strategy by adapting low-order target feature statistics (Liu et al., 2023; X. Liu et al., 2021).

Overall, these approaches predominantly address image appearance, feature distributions, or dense pseudo-label reliability, whereas explicit adaptation of vascular hierarchy and topological connectivity remains underexplored.

### *2.2 Structural and Topological Priors for Vessel Segmentation*

Vessel segmentation requires preserving thin branches, tubular continuity, and global topology, which cannot be fully captured by pixel-wise or region-based losses alone. To address this issue, prior studies have introduced structural and topological priors. Classical vesselness filters, such as the Frangi filter (Frangi et al., 1998) enhance tubular structures through multi-scale Hessian analysis and have been widely used for vessel enhancement and segmentation. Recent works have further incorporated Frangi responses into deep networks, for example as pseudo labels for pretraining (Shi et al., 2025). Topology-aware losses, such as clDice (Shit et al., 2021) and cbDice (Shi et al., 2024), improve connectivity by emphasizing centerline or vessel-diameter-sensitive structural agreement rather than only mask overlap. Beyond loss design, explicit structural modeling has also been explored. Graph-based methods represent vessels as nodes and edges and use graph reasoning to capture long-range connectivity beyond local convolutional predictions, for example by integrating GNNs into vessel segmentation (Shin et al., 2019) or constructing label-derived graphs and auxiliary graph branches for topology-aware learning (R. Li et al., 2022). More recently, GraphSeg (Liu et al., 2026) constructed a statistical retinal graph atlas from source-domain vessel annotations and introduced a deformable graph prior to guide structure-preserving image decomposition and segmentation. Other architectures introduce dedicated modules for structural modeling, such as recurrent blocks for vessel boundary modeling (X. Li et al., 2022) or shape-prior modules for domain generalization (Chen et al., 2024).

These studies demonstrate the importance of vessel-specific structural modeling. However, most of them are developed from fully annotated datasets, where reliable pixel-wise annotations or label-derived graphs are available. In source-free adaptation settings, target supervision is derived from noisy pseudo labels, and directly applying dense structural modules or topology-aware losses may amplify incorrect skeletons and incomplete vessel trees. Graph-based reasoning offers a more suitable weakly supervised alternative, as relational message passing can propagate information from high-confidence vessel regions to ambiguous or low-confidence candidates and thereby support pseudo label denoising (Zhang et al., 2022; Zhong et al., 2019).

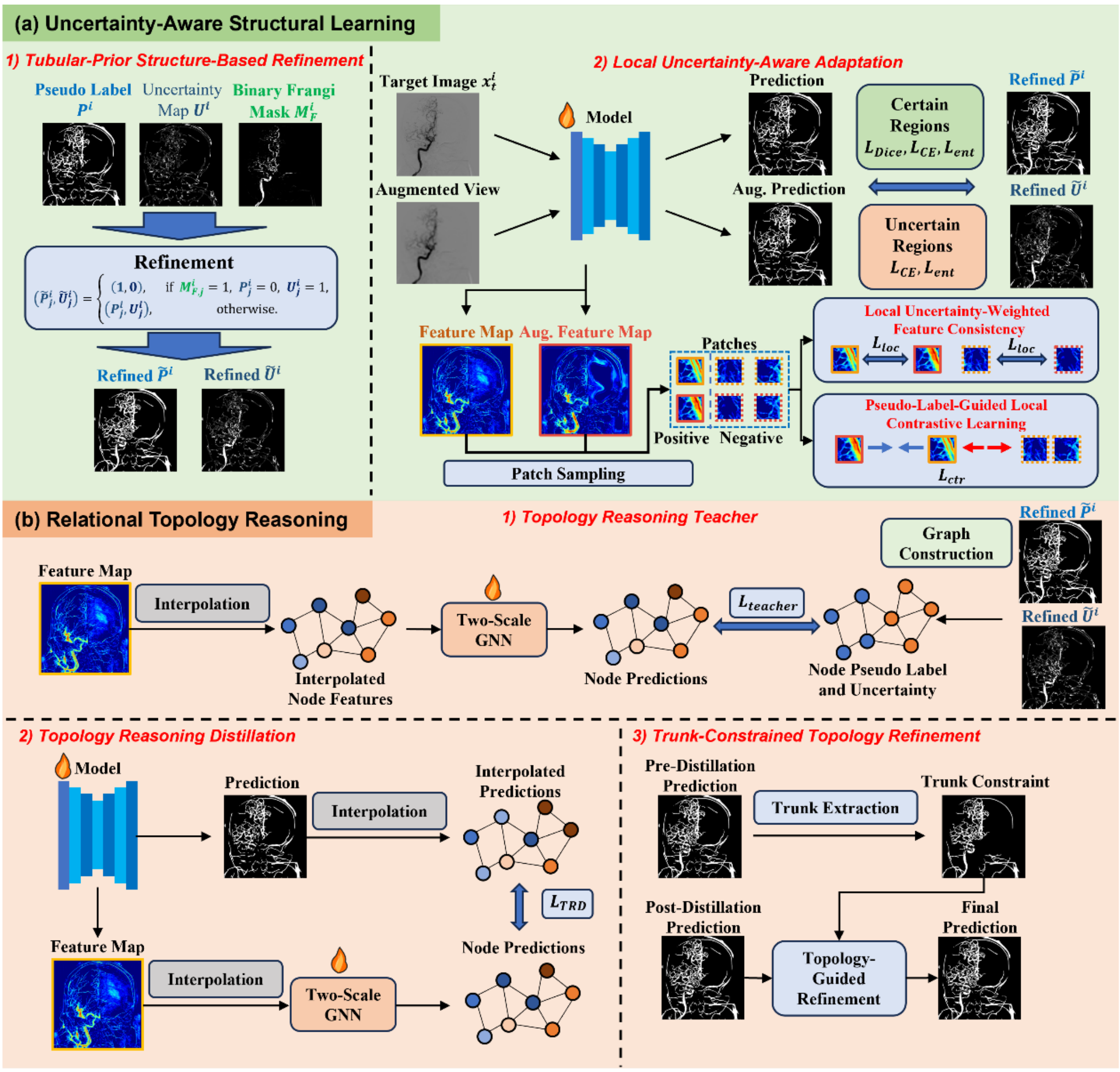

**Fig. 1. Overview of VesselGDA, a hierarchical structure-centered framework for source-free vessel adaptation.** (a) Uncertainty-Aware Structural Learning combines Tubular-Prior Structure-Based Refinement, Local Uncertainty-Weighted Feature Consistency, Pseudo-Label-Guided Local Contrastive Learning, and Reliability-Modulated Pseudo Supervision to establish a robust target-domain vascular trunk. (b) Relational Topology Reasoning constructs a target-specific sparse vessel graph and employs a two-scale GNN as a Topology Reasoning Teacher. Topology Reasoning Distillation distills its connectivity-aware node predictions into the dense CNN to recover weak and fragmented branches. At inference, Trunk-Constrained Topology Refinement retains newly recovered vessels connected to the stable pre-distillation trunk while suppressing isolated false-positive responses. Flame symbols indicate trainable networks.

## 3 Methods

### *3.1 Overview*

The proposed VesselGDA performs end-to-end source-free adaptation of a pretrained vessel segmentation model to an unlabeled target domain using an innovative structure-centered hierarchical strategy, without access to source images, source annotations, or target annotations. VesselGDA is applicable to both SFUDA and single-case TTA. The overall framework is illustrated in Fig. 1.

## *3.2 Uncertainty-Aware Structural Learning*

In this stage, VesselGDA performs uncertainty-aware structural learning in the dense image space to stabilize vascular trunks by integrating tubular priors, uncertainty-aware pseudo supervision, and representation consistency learning.

### *3.2.1 Tubular-Prior Structure-Based Refinement*

Initial pseudo labels are often fragmented under domain shift, particularly around vessel termini and low-contrast regions. We therefore introduce Tubular-Prior Structure-Based Refinement, which incorporates the Frangi vesselness response as a complementary structural prior

Let $\mathcal{D}_s = \{x_s^i, y_s^i\}$ denote the labeled source domain and $\mathcal{D}_t = \{x_t^i\}$ denote the unlabeled target domain. Pseudo-labels $P^i$ and uncertainty maps $U^i$ are constructed using traditional augmentation-based methods (Vibashan et al., 2024), and a binary Frangi mask $M_F^i$ is also generated to provide traditional tubular priors. Detailed methods are shown in Supplementary Material S2.1-S2.3 (pp. 2-3).

The refinement follows an uncertainty-aware strategy. Let $\tilde{P}^i$ and $\tilde{U}^i$ denote the refined pseudo label and uncertainty map, respectively. For each pixel or voxel $j$,

$$\left(\tilde{P}_j^i, \tilde{U}_j^i\right) = \begin{cases} (1,0), & \text{if } M_{F,j}^i = 1,\ P_j^i = 0,\ U_j^i = 1, \\ (P_j^i, U_j^i), & \text{otherwise.} \end{cases} \tag{1}$$

Frangi therefore expands structurally plausible false-negative candidates as uncertain positives without overriding certain positive predictions, providing conservative structural supervision rather than hard vessel labels.

### *3.2.2 Local Uncertainty-Aware Adaptation*

Source-free vessel adaptation must cope with both severe foreground sparsity and spatially varying pseudo-label reliability. Although tubular priors provide complementary vessel candidates, their responses may remain unreliable in low-contrast regions (Mahapatra et al., 2022). Whole-image regularization can be dominated by background, while indiscriminate pseudo supervision can reinforce uncertain target predictions. We introduce Local Uncertainty-Aware Adaptation to couple local representation learning with pseudo-label reliability. Local feature consistency gives greater weight to vessel-relevant and locally uncertain regions, whereas contrastive learning uses reliable foreground and background anchors to construct class-consistent patch representations. Reliability-modulated pseudo supervision further controls how certain and uncertain regions contribute to dense adaptation. In this design, uncertainty determines both where to strengthen local invariance and which samples provide reliable class-discriminative supervision, establishing complementary constraints for stabilizing the target-domain vascular backbone before topology reasoning.

Let $p^i = f_\theta(x_t^i)$ denote the vessel probability map predicted for target sample $x_t^i$ in the adaptation process, and let $\tilde{P}^i$ and $\tilde{U}^i$ denote the refined pseudo label and certainty map obtained in Section 3.2.1. Here, $\tilde{U}_j^i = 1$ indicates a locally certain prediction and $\tilde{U}_j^i = 0$ indicates an uncertain prediction. The overall objective is

$$\mathcal{L}_{\mathrm{LUA}} = \lambda_{\mathrm{sup}}\mathcal{L}_{\mathrm{sup}} + \lambda_{\mathrm{ent}}\mathcal{L}_{\mathrm{ent}} + \lambda_{\mathrm{loc}}\mathcal{L}_{\mathrm{loc}} + \lambda_{\mathrm{ctr}}\mathcal{L}_{\mathrm{ctr}} \tag{2}$$

where $\mathcal{L}_{\mathrm{loc}}$ and $\mathcal{L}_{\mathrm{ctr}}$ are the proposed local representation constraints, while $\mathcal{L}_{\mathrm{sup}}$ and $\mathcal{L}_{\mathrm{ent}}$ provide conventional pseudo-label supervision and prediction regularization, respectively. The weighting coefficients are reported in Table S2 (pp. 11).

## Local Uncertainty-Weighted Feature Consistency

Consistency regularization is commonly used to stabilize target-domain representations by encouraging an image and its augmented view to produce similar features. However, global feature consistency is easily dominated by background regions because vessels are spatially sparse. We therefore impose consistency on randomly sampled local patches and weight each location according to foreground status and local certainty.

To address this limitation, we impose consistency over randomly sampled local patches and modulate each location according to its foreground status and local certainty. Given a target image $x_t^i$ and an augmented view (augmentation operation is shown in Table S1, Supplementary Material pp. 11)

$$x_{t,a}^i = \mathcal{T}_a(x_t^i) \tag{3}$$

We extract the corresponding intermediate feature maps $F^i$ and $F_a^i$. For geometric transformations, the augmented feature map is transformed back to the coordinate system of the original image before comparison. Let $\mathcal{R}_m$ denote the $m$-th randomly sampled patch. The local consistency objective is defined as

$$\mathcal{L}_{\mathrm{loc}} = \frac{1}{M}\sum_{m=1}^{M} \frac{\sum_{j\in\mathcal{R}_m} w_j^i \parallel F_j^i - F_{a,j}^i \parallel_1}{\sum_{j\in\mathcal{R}_m} w_j^i + \epsilon} \tag{4}$$

where $M$ is the number of sampled patches and $\epsilon$ is a small constant. The local weight is defined as

$$w_j^i = 1 + \alpha_{\mathrm{fg}}\tilde{P}_j^i + \alpha_{\mathrm{unc}}\left(1-\tilde{U}_j^i\right) \tag{5}$$

The resulting weighting emphasizes vessel-relevant and locally uncertain regions, reducing domination by homogeneous background areas.

## Pseudo-Label-Guided Local Contrastive Learning

Feature consistency encourages invariance between augmented views, but does not explicitly improve vessel–background separability. We therefore further introduce a pseudo-label-guided local contrastive objective. Unlike pixel-wise contrastive learning, which is sensitive to isolated noisy pseudo labels, the proposed formulation constructs representations from local patches and aggregate features according to their pseudo class.

Patch centers are sampled from certain foreground and certain background locations,

i.e., locations satisfying $\tilde{U}_j^i = 1$. For a patch $\mathcal{R}_m$ centered at a location with pseudo class $c_m \in \{0,1\}$, only features whose pseudo labels agree with the center class are aggregated:

$$z_m^i = \frac{\sum_{j \in \mathcal{R}_m} \mathbb{I}\left(\tilde{P}_j^i = c_m\right) F_j^i}{\sum_{j \in \mathcal{R}_m} \mathbb{I}\left(\tilde{P}_j^i = c_m\right) + \epsilon} \tag{6}$$

For every anchor representation $z_m^i$, the patch extracted at the corresponding spatial location from the augmented feature map forms the positive representation $z_m^{i,+}$. A patch centered on a certain location with the opposite pseudo class is selected as the negative representation $z_m^{i,-}$. The contrastive loss is

$$\mathcal{L}_{\text{ctr}} = -\frac{1}{M} \sum_{m=1}^{M} \log \frac{\exp(\text{sim}(z_m^i, z_m^{i,+})/\tau)}{\exp(\text{sim}(z_m^i, z_m^{i,+})/\tau) + \exp(\text{sim}(z_m^i, z_m^{i,-})/\tau)} \tag{7}$$

where $\text{sim}(\cdot,\cdot)$ denotes cosine similarity and $\tau$ is the temperature parameter.

Class-consistent aggregation and reliable anchor sampling reduce pseudo-label contamination, while the contrastive objective promotes augmentation-invariant intra-class representations and vessel-background separation. Together, $\mathcal{L}_{\text{loc}}$ and $\mathcal{L}_{\text{ctr}}$ provide complementary local representation regularization: the former emphasizes locally uncertain and vessel-relevant regions, whereas the latter establishes discriminative vessel–background feature organization using reliable pseudo supervision.

## Reliability-Modulated Pseudo Supervision

In addition to the proposed local representation objectives, we use standard segmentation losses to optimize the dense prediction. The certain and uncertain regions are defined as

$$\Omega_c^i = \{j \mid \tilde{U}_j^i = 1\}, \Omega_u^i = \{j \mid \tilde{U}_j^i = 0\} \tag{8}$$

Certain regions receive both Dice and cross-entropy supervision, whereas uncertain regions receive only a weighted cross-entropy constraint:

$$\begin{aligned} \mathcal{L}_{\text{sup}} = \quad & \mathcal{L}_{\text{Dice}}\left(p_{\Omega_c}^i, \tilde{P}_{\Omega_c}^i\right) + \lambda_c \mathcal{L}_{\text{CE}}\left(p_{\Omega_c}^i, \tilde{P}_{\Omega_c}^i\right) \\ & + \lambda_u \mathcal{L}_{\text{CE}}\left(p_{\Omega_u}^i, \tilde{P}_{\Omega_u}^i\right) \end{aligned} \tag{9}$$

Where $\cdot_{\Omega_c}^i$ and $\cdot_{\Omega_u}^i$ denote regions within $\Omega_c^i$ and $\Omega_u^i$, respectively. Dice supervision is restricted to certain regions because its regional coupling may propagate erroneous shapes when applied to uncertain pseudo labels. In contrast, the weaker point-wise cross-entropy term allows uncertain vessel candidates introduced by tubular-prior refinement to participate conservatively in adaptation.

## Entropy regularization

Following common unsupervised adaptation practice, an entropy-minimization objective is applied to encourage confident target-domain predictions:

$$\mathcal{L}_{\mathrm{ent}} = -\frac{1}{|\Omega^i|}\sum_{j\in\Omega^i}\left[p_j^i \log p_j^i + (1-p_j^i)\log(1-p_j^i)\right] \tag{10}$$

Where $\Omega^i$ denotes all pixels in the image. The entropy term is used as a generic target-domain regularizer rather than a vessel-specific contribution.

## 3.3 Relational Topology Reasoning

Dense uncertainty-aware adaptation establishes reliable vascular support, which serves as the structural reference for subsequent branch recovery. Relational Topology Reasoning constructs a target-specific vessel graph, uses a GNN teacher to learn connectivity-aware predictions, and distills these predictions into the dense CNN with greater emphasis on thin vessels. The final segmentation combines the stabilized trunk with post-distillation components that overlap it, linking topology-reasoning-guided branch recovery to the vascular support established in the preceding stage. This enables relational structural information to guide target adaptation while retaining efficient dense inference.

### 3.3.1 Target-Specific Vessel Graph Construction

For each target sample $x_t^i$, we construct a two-scale target-specific vessel graph

$$\mathcal{G}_i^{(s)} = \left(\mathcal{V}_i^{(s)}, \mathcal{E}_i^{(s)}, \mathcal{W}_i^{(s)}\right), s \in \{c, f\} \tag{11}$$

where $s = c$ and $s = f$ denote the coarse- and fine-scale graphs, respectively. Inspired by (R. Li et al., 2022) who constructed vessel graphs from ground-truth vascular trees for supervised vessel segmentation, we extend this formulation to the source-free setting by replacing deterministic annotations with pseudo labels and uncertainty maps, thereby enabling target-specific graph construction and topology reasoning under noisy unlabeled supervision. Detailed graph construction process is explained in Supplementary Material S2.4 (pp. 3).

### 3.3.2 Topology Reasoning Teacher

The key innovation of this module lies in the topology reasoning teacher. Weak and fragmented vessel candidates often have ambiguous local appearance, making it difficult to determine their vessel membership from dense predictions alone. Their surrounding vascular context provides complementary evidence: a low-confidence candidate may connect otherwise separated vessel segments, whereas an isolated vessel-like response may lack consistent structural support. We therefore introduce a **topology reasoning teacher** that conditions each node prediction on neighboring candidates in the target-specific vessel graph. This design provides connectivity-aware supervision from unlabeled target data, which is subsequently distilled into the dense CNN to guide branch recovery without requiring the GNN during dense inference.

Let $F_\theta^i$ denote an intermediate feature map extracted from the adapting CNN. Dense image features are projected to graph nodes through coordinate-based interpolation:

$$\mathbf{H}_{i,n}^{(s,0)} = \Phi\left(F_\theta^i, \mathbf{r}_{i,n}^{(s)}\right) \tag{12}$$

where $\Phi(\cdot)$ denotes bilinear interpolation for 2D images and trilinear interpolation for 3D volumes. The refined pseudo labels and certainty indicators are projected to the same node coordinates:

$$\hat{y}_{i,n}^{(s)} = [\Phi\left(\tilde{P}^i, \mathbf{r}_{i,n}^{(s)}\right) > 0.5], u_{i,n}^{(s)} = [\Phi\left(\tilde{U}^i, \mathbf{r}_{i,n}^{(s)}\right) > 0.5] \tag{13}$$

The coarse and fine graphs are processed by separate graph-attention encoders. To combine long-range structural context with local branch detail, information is exchanged between the coarse and fine graphs through Jackson non-uniform spatial interpolation. The cross-scale representations are fused and processed by additional graph-attention layers to produce the teacher probability. The topology reasoning teacher is formulated as

$$q_{i,n}^{(s)} = g_\phi\left(\mathcal{G}_i^{(c)}, \mathcal{G}_i^{(f)}, \mathbf{H}_i^{(c,0)}, \mathbf{H}_i^{(f,0)}\right)_n \tag{14}$$

where $g_\phi$ denotes the topology reasoning teacher parameterized by $\phi$.

The teacher is optimized using weak node-level supervision derived from the refined pseudo labels:

$$\mathcal{L}_{\text{teacher}} = \frac{1}{\sum_s N_i^{(s)}} \sum_{s \in \{c,f\}} \sum_{n=1}^{N_i^{(s)}} \omega_{i,n}^{\text{node}} \, \mathcal{L}_{\text{BCE}}\left(q_{i,n}^{(s)}, \hat{y}_{i,n}^{(s)}\right) + \lambda_{\text{ge}} \mathcal{L}_{\text{ent}}^{\text{graph}} \tag{15}$$

where

$$\omega_{i,n}^{\text{node}} = \lambda_{\text{cer}} u_{i,n}^{(s)} + \lambda_{\text{unc}}\left(1 - u_{i,n}^{(s)}\right) \tag{16}$$

$\lambda_{\text{cer}}$ and $\lambda_{\text{unc}}$ are weight factors for certain and uncertain nodes, and $N_i^{(s)}$ represents number of nodes in $\mathcal{G}_i^{(s)}$.

Here, certain nodes receive stronger supervision, whereas uncertain nodes remain available for relational reasoning with reduced pseudo-label influence. The graph entropy term is

$$\mathcal{L}_{\text{ent}}^{\text{graph}} = -\frac{1}{\sum_s N_i^{(s)}} \sum_{s,n} \left[q_{i,n}^{(s)} \log q_{i,n}^{(s)} + \left(1 - q_{i,n}^{(s)}\right) \log\left(1 - q_{i,n}^{(s)}\right)\right] \tag{17}$$

Although trained from noisy node pseudo labels, the teacher does not reproduce them independently; graph message passing allows each node to be reassessed using neighboring structural context. Consequently, isolated pseudo-positive responses can be suppressed, while weak candidates supported by plausible vascular connections can receive higher vessel confidence.

### 3.3.3 Topology Reasoning Distillation

After the topology reasoning teacher has acquired stable relational representations, its connectivity-aware predictions are transferred to the dense CNN through topology reasoning distillation. This process enables graph-space reasoning to influence the dense segmentation network without requiring the GNN during standard dense prediction.

For each graph node, the CNN prediction map $p^i$ is sampled at the corresponding coordinate:

$$p_{i,n}^{\text{cnn},(s)} = \Phi\left(p^i, \mathbf{r}_{i,n}^{(s)}\right) \tag{18}$$

The topology reasoning teacher prediction of the fine level $q_{i,n}^{(f)}$ is used as the structural target. To preserve confidence differences and avoid probability saturation, both teacher and student predictions are transformed into logit space:

$$z_{i,n}^{\text{cnn},(f)} = \text{logit}\left(p_{i,n}^{\text{cnn},(f)}\right), z_{i,n}^{\text{tea},(f)} = \text{logit}(q_{i,n}^{(f)}) \tag{19}$$

The topology reasoning distillation loss is defined as

$$\mathcal{L}_{\text{TRD}} = \frac{1}{N_i^{(f)}} \sum_{n=1}^{N_i^{(f)}} \omega_{i,n}^{\text{thin}} \text{SmoothL1}\left(z_{i,n}^{\text{cnn},(f)}, z_{i,n}^{\text{tea},(f)}\right) \tag{20}$$

Since the dense vascular trunk has already been stabilized in Section 3.2, the distillation is designed to place greater emphasis on fine-vessel nodes. Let $d_{i,n}$ denote the local vessel radius obtained by sampling the distance transform of the refined pseudo label. The thickness-aware weight is defined as

$$\omega_{i,n}^{\text{thin}} = \begin{cases} \omega_{\text{thin}}\left(1 - \dfrac{d_{i,n}}{\tau_d}\right) + \dfrac{d_{i,n}}{\tau_d}, & d_{i,n} \leq \tau_d, \\ \omega_{\text{thick}}\exp(-\gamma\left(d_{i,n} - \tau_d\right)), & d_{i,n} > \tau_d, \end{cases} \tag{21}$$

where $\omega_{\text{thin}} > \omega_{\text{thick}}$ are predefined weight factors. Thin-vessel nodes therefore receive stronger topology supervision, while dominant trunk regions are prevented from overwhelming the distillation objective.

During the distillation stage, all losses introduced in Section 3.2 and the teacher loss remain active. The complete adaptation objective becomes

$$\mathcal{L}_{\text{total}} = \mathcal{L}_{\text{LUA}} + \lambda_{\text{teacher}}\mathcal{L}_{\text{teacher}} + \lambda_{\text{TRD}}\mathcal{L}_{\text{TRD}}. \tag{22}$$

Before topology reasoning distillation is activated, the model is optimized without $\mathcal{L}_{\text{TRD}}$:

$$\mathcal{L}_{\text{warm}} = \mathcal{L}_{\text{LUA}} + \lambda_{\text{teacher}}\mathcal{L}_{\text{teacher}} \tag{23}$$

Through this distillation process, the CNN learns to internalize relational information that complements its local appearance representation, improving weak-branch recovery and suppressing isolated vessel-like responses.

### 3.3.4 Trunk-Constrained Topology Refinement

Trunk-Constrained Topology Refinement combines the complementary outputs of the two adaptation stages to construct the final vessel segmentation. The pre-distillation prediction provides a trunk reference established through uncertainty-aware structural learning, while the post-distillation prediction provides branch extensions informed by relational topology reasoning. Retaining the trunk reference together with post-distillation connected components that overlap it imposes an explicit consistency rule between the two stages. This allows recovered branches to contribute when they remain connected to the established vascular support.

Let $p^i$ and $p^i_{\text{post}}$ denote predictions from the pre-distillation and post-distillation CNNs, respectively. A stable trunk mask is obtained by thresholding $p^i$ and retaining connected components larger than a predefined threshold:

$$T^i = \text{CCF}\left(\mathbb{I}\left[p^i \geq \tau_p\right]; \tau_{\text{cc}}\right) \tag{24}$$

where $\text{CCF}$ denotes connected-component filtering.

The post-distillation prediction is decomposed into connected components$\left\{C_{i,k}^{\text{post}}\right\}_{k=1}^{K_i}$. A component is retained when it intersects or connects to the stable trunk:

$$\hat{Y}_i = T^i \cup \bigcup_{k: C_{i,k}^{\text{post}} \cap T^i \neq \emptyset} C_{i,k}^{\text{post}} \tag{25}$$

# 4 Experimental Settings

## *4.1 Datasets*

The study was reviewed and approved by the Institutional Review Board of Union Hospital, Tongji Medical College, Huazhong University of Science and Technology (No.2022-IEC-0201-01). Written informed consent was obtained from all participants. Each experimental setting includes labeled source-domain training data and annotated target-domain test data, with target annotations used exclusively for evaluation. Under SFUDA, the complete unlabeled target training set is used for adaptation, whereas under strict single-case TTA, each target test case is adapted independently. The same pretrained source models and test sets are used for both protocols in each adaptation setting. The main experiments focus on 2D Fundus-to-DSA adaptation across imaging modalities and anatomical regions and 3D TOF-MRA-to-SNAP-MRA adaptation across MR acquisition sequences and contrast mechanisms. Representative source- and target-domain images are provided in Fig. S1 (Supplementary Material pp. 15), and additional 2D Fundus-to-Fundus experiments are described in Supplementary Material S3.1.

### *4.1.1 Fundus-to-DSA Adaptation*

Fundus-to-DSA adaptation is a 2D cross-modality and cross-anatomy vessel segmentation task and serves as a primary evaluation setting in this study. The source and target domains differ simultaneously in imaging modality, anatomical region, image formation mechanism, vessel-scale distribution, foreground–background contrast, and background appearance. Specifically, the source images are color retinal fundus photographs depicting retinal vascular trees, whereas the target images are grayscale digital subtraction angiography (DSA) images depicting cerebral arteries.

This cross-modality and cross-anatomy transfer produces a substantially larger domain gap than conventional cross-device adaptation within the same imaging modality.

The labeled source domain is the FIVES retinal fundus dataset (Jin et al., 2022), for which the official training set of 600 images is used to train the source segmentation model. The target domain contains two public cerebral DSA datasets, DIAS (W. Liu et al., 2024) and DSCA (J. Zhang et al., 2025), with cerebral arteries defined as the segmentation target. For DIAS, we follow the official split and use 30 samples as the unlabeled target-domain adaptation set and 20 samples as the test set; the additional official validation set is not used. For DSCA, the official split containing 180 training samples and 44 test samples is adopted, with the training samples treated as unlabeled during adaptation.

All these 2D images are standardized to a spatial resolution of ($1024 \times 1024$). Images with non-square fields of view are first zero-padded to a square shape and subsequently resampled. Additional modality-specific preprocessing and input-channel configurations are described in Section 4.2.

### *4.1.2 TOF-MRA-to-SNAP-MRA Adaptation*

TOF-MRA-to-SNAP-MRA adaptation is a 3D volumetric cross-sequence vessel segmentation task that evaluates adaptation between MR acquisition sequences with different vascular contrast characteristics. Although both domains depict intracranial vasculature using magnetic resonance imaging, time-of-flight magnetic resonance angiography (TOF-MRA) and Simultaneous Non-contrast Angiography and intraPlaque hemorrhage imaging (SNAP-MRA) rely on substantially different acquisition and contrast mechanisms. TOF-MRA provides predominantly bright-blood vascular contrast, whereas the original SNAP-MRA images exhibit black-blood contrast and different tissue and background signal distributions. Intensity inversion is applied to SNAP-MRA to make the overall vessel polarity more compatible with TOF-MRA; however, considerable residual domain gaps remain because inversion cannot eliminate differences in acquisition physics, tissue contrast, vascular conspicuity, noise characteristics, and background appearance.

The labeled source domain is the CAS 2023 TOF-MRA dataset, containing 100 volumes for source-model training (https://coda-lab.lisn.upsaclay.fr/competitions/9804). The target domain is an in-house SNAP-MRA dataset containing 63 volumes, of which 51 are used as the unlabeled target-domain adaptation set and 12 are held out for testing. The adaptation and test sets are patient-disjoint, with no patient represented in both partitions. The SNAP-MRA vessel annotations were delineated by a reviewer with five years of experience and subsequently verified by a radiologist with twenty years of experience. Target annotations are not accessed during adaptation and are used exclusively for evaluation.

All TOF-MRA and SNAP-MRA volumes are resampled to a common voxel spacing of ($0.4 \times 0.4 \times 0.78$ mm). Further preprocessing and volumetric training configurations are provided in Section 4.2.

## *4.2 Implementation Details*

### *4.2.1 Fundus-to-DSA adaptation*

Firstly, we trained a source domain model using the labeled source domain data from the FIVES fundus vessel segmentation dataset. Following AIF-SFDA (H. Li et al., 2025), the source model was based on ResUNet, and was trained with batch size of 8 for 200 epochs, using Adam optimizer with learning rate of 1e-3. In the adaptation stage, the adaptation batch size was 1, and the learning rate was 1e-6 using the Adam optimizer for both SFUDA setting and TTA setting. The single-channel grayscale image is duplicated into three channels and input to the network. Detailed hyperparameters can be seen in Table S2 (Supplementary Material pp. 11).

### *4.2.2 TOF-MRA-to-SNAP-MRA Adaptation*

We first train a source-domain segmentation model using the labeled data from the CAS 2023 TOF-MRA dataset. The 3D backbone follows nnU-Net with a voxel spacing of $0.4 \times 0.4 \times 0.78$ mm and a patch size of $192 \times 224 \times 40$. The source model was trained using SGD (initial learning rate 0.01, batch size 3, foreground oversampling 0.66). For adaptation, Adam with a learning rate of 1e-6, batch size 1, and foreground oversampling 0.99 was used for both SFUDA and TTA. Full configurations are provided in Table S2 (Supplementary Material pp. 11).

## *4.3 Comparing Methods and Metrics*

We compared the proposed VesselGDA with several state-of-the-art source-free domain adaptation (SFUDA) methods and test-time adaptation (TTA) methods. Given the limited number of SFUDA approaches specifically designed for vessel segmentation, we included methods developed for both vessel segmentation and general structured medical image segmentation to ensure a comprehensive evaluation. Specifically, AIF-SFDA (H. Li et al., 2025) , SFDA-FSM (Yang et al., 2022), CLMS (W. Li et al., 2025) , UPL-SFDA (Wu et al., 2023) and TT-SFUDA (Vibashan et al., 2024) are used as SFUDA baselines. As for TTA methods, we compare with CoTTA (Wang et al., 2022) and PASS (C. Zhang et al., 2025). To ensure a fair comparison, the same trained source model is adopted across all compared methods for SFUDA and TTA methods.

For additional reference, AdaptSegNet (Tsai et al., 2018) and MLAL-PDSF (J. Liu et al., 2024), are evaluated as representative UDA baselines. We also compare with two state-of-the-art 2D large pretrained segmentation models, MedSAM (Ma et al., 2024) and UniverSeg (Butoi et al., 2023) in the Fundus-to-DSA adaptation setting. We consider both target-label-free Frangi prompts and target-label-assisted ground truth (GT) prompts for Universeg, the latter following the original UniverSeg setting. Detailed prompting protocols are provided in Supplementary Material S3.2 (pp. 6).

To provide a clear performance context, we also report two reference bounds: (1) a lower bound (“Source”), where the source-trained model is directly applied to the target domain without adaptation, and (2) an upper bound (“Oracle”), where the model is fully supervised using labeled target-domain data. The upper bound is not reported in TOF-MRA-to-SNAP-MRA setting due to the unavailability of complete target domain annotations.

As most compared methods are originally designed for 2D scenarios (including AIF-

SFDA, SFDA-FSM, CLMS, CoTTA, AdaptSegNet, MLAL-PDSF, and PASS), we extend them to 3D settings same as VesselGDA to ensure fair comparison in the TOF-MRA-to-SNAP-MRA tasks.

Performance was evaluated using Dice, mIoU, clDice, and the 95th-percentile Hausdorff distance (HD95). Dice and mIoU measure region overlap, but high overlap scores can coexist with missing thin branches or local vessel discontinuities because these structures occupy only a small fraction of the vessel foreground. We therefore include clDice (Shit et al., 2021) which evaluates the consistency between segmentation masks and vessel centerlines and provides a topology-sensitive assessment of vascular continuity and branch preservation. HD95 complements these measures by quantifying large boundary deviations between predicted and reference segmentations, providing an assessment of geometric accuracy with reduced sensitivity to extreme outliers compared with the maximum Hausdorff distance. Metric definitions are provided in Table S3. Statistical significance against the best competing SFUDA or TTA method was assessed using two-sided Wilcoxon signed-rank tests.

## *4.4 Ablation Study*

Ablation studies were conducted on DIAS and SNAP-MRA under SFUDA to evaluate the hierarchical design. Starting from augmentation-based pseudo-label adaptation, we progressively introduced Tubular-Prior Structure-Based Refinement, Local Uncertainty-Weighted Feature Consistency, Pseudo-Label-Guided Local Contrastive Learning, and Relational Topology Reasoning. Additional mechanism analyses are provided in Supplementary Material S3.3 (pp. 7).

## *4.5 Vessel-size-specific Performance Analysis*

Vessel-size-specific evaluation was performed using ground-truth-derived local vessel diameters. Large and small vessels were defined using dataset-specific percentile thresholds, with fixed evaluation regions shared across all methods to avoid method-dependent vessel-width bias. Dice and clDice were evaluated separately for large and small vessel regions. Detailed construction is provided in Supplementary Material S3.4 (pp. 8).

## 4.6 *Parameter sensitivity analysis*

Sensitivity to the Topology Reasoning Distillation weight $\lambda_{\mathrm{TRD}}$ (Eq. 22) was evaluated on DIAS using values of 0.5, 1, 2, 4, and 8, with all other hyperparameters fixed; the default value was 2. Performance was assessed using Dice, clDice, mIoU, and HD95.

# **5 Results**

## *5.1 Comparative Experiments*

### *5.1.1 Fundus-to-DSA adaptation*

The quantitative results are summarized in Table 1. Under the severe cross-modality and cross-anatomy shift from fundus photography to DSA, direct transfer of the source model resulted in substantial performance degradation. In contrast, VesselGDA consistently achieved the best overall performance under the SFUDA setting on both datasets, outperforming competing methods on a great scale. On DIAS, VesselGDA substantially outperformed the strongest competing SFUDA methods across all metrics (69.78% Dice, 67.88% clDice, 53.89% mIoU, and 34.03 HD95; improvements of 15.17 ($p < 0.001$ compared with the strongest competing SFUDA method), 10.09 ($p < 0.001$), and 15.14 ($p < 0.001$) percentage points in Dice, clDice, and mIoU, respectively, with a 40.57 reduction in HD95, $p < 0.01$). Similarly, clear improvements were obtained on DSCA (64.88% Dice, 70.72% clDice, 48.40% mIoU, and 47.51 HD95; improvements of 4.20 ($p < 0.05$), 14.63 ($p < 0.001$), and 4.16 ($p < 0.05$) percentage points in Dice, clDice, and mIoU, respectively, with a 38.81 reduction in HD95, $p < 0.001$). The particularly large gains in clDice and HD95 demonstrate the advantage of the proposed method in preserving vascular connectivity and suppressing structural outliers under severe domain shifts.

VesselGDA also remained effective under the strict single-case TTA setting, outperforming the strongest competing TTA methods in Dice, clDice, and mIoU on both DSA datasets. On DIAS, VesselGDA achieved 65.27% Dice, 64.28% clDice, and 49.25% mIoU, corresponding to improvements of 18.79 ($p < 0.001$ compared with the strongest competing TTA method for each metric), 14.62 ($p < 0.001$), and 18.09 ($p < 0.001$) percentage points, respectively. Similarly, on DSCA, VesselGDA achieved 58.62% Dice, 63.91% clDice, and 41.92% mIoU, corresponding to improvements of 11.85 ($p < 0.001$ compared with the strongest competing TTA method for each metric), 21.11 ($p < 0.001$), and 10.79 ($p < 0.001$) percentage points, respectively. Notably, the SFUDA version of VesselGDA further surpassed the representative UDA approaches despite requiring no access to source images or annotations during adaptation. Large pretrained segmentation models, including MedSAM (DIAS: 10.18% Dice, DSCA:11.25% Dice) and UniverSeg (DIAS: 55.90% Dice, DSCA: 52.85% Dice), also showed substantially inferior performance, even with ground-truth-based prompts. indicating that heterogeneous pretraining alone remains insufficient for this challenging vessel-specific segmentation task.

The qualitative results in Fig. 2 are consistent with these quantitative findings. Competing methods frequently produced fragmented major vessels, missing peripheral branches, and isolated false-positive responses, whereas VesselGDA generated more complete and structurally coherent vascular trees. These results further support the hierarchical structure-aware design of VesselGDA, in which reliable vascular support is first stabilized in the dense image space and subsequently complemented by relational topology reasoning for weak-branch recovery.

**Table 1. Comparative results of Fundus-to-DSA vessel segmentation adaptation.** Performance comparison on DIAS and DSCA using FIVES as the source domain. The best SFUDA or TTA results are in bold while the second-best results are underlined. Statistical significance is assessed by Wilcoxon signed-rank test against the best competing SFUDA or TTA method for each metric. * $p < 0.05$, ** $p < 0.01$, and *** $p < 0.001$.

| Method | DIAS | DSCA |
| --- | --- | --- |

| | | Dice | clDice | mIoU | HD95 | Dice | clDice | mIoU | HD95 |
|---|---|---|---|---|---|---|---|---|---|
| Source | | 46.50 | 49.67 | 31.17 | 77.51 | 46.79 | 42.82 | 31.15 | 91.38 |
| SFUDA Methods | TT-SFUDA | <u>54.61</u> | <u>57.79</u> | 38.47 | 80.38 | <u>60.68</u> | <u>56.09</u> | <u>44.24</u> | 96.65 |
| | UPL-SFDA | 51.15 | 54.42 | 35.37 | <u>74.60</u> | 59.07 | 53.65 | 42.48 | <u>86.32</u> |
| | SFDA-FSM | 49.04 | 53.41 | 33.42 | 99.46 | 53.66 | 47.56 | 37.25 | 86.79 |
| | CLMS | 52.44 | 54.66 | 36.39 | 78.76 | 56.46 | 53.61 | 39.75 | 96.46 |
| | AIF-SFDA | 54.44 | 56.36 | <u>38.75</u> | 130.72 | 48.49 | 47.80 | 32.43 | 189.46 |
| | VesselGDA (SFUDA) | **69.78***** | **67.88***** | **53.89***** | **34.03**** | **64.88*** | **70.72***** | **48.40*** | **47.51***** |
| TTA Methods | CoTTA | 46.34 | 49.52 | 31.04 | **77.48** | 46.48 | 42.51 | 30.89 | <u>91.28</u> |
| | PASS | <u>46.48</u> | <u>49.66</u> | <u>31.16</u> | <u>77.52</u> | <u>46.77</u> | <u>42.80</u> | <u>31.13</u> | 91.50 |
| | VesselGDA (TTA) | **65.27***** | **64.28***** | **49.25***** | 87.88 | **58.62***** | **63.91***** | **41.92***** | **77.45** |
| UDA Methods | AdaptSegNet | 47.23 | 50.88 | 31.56 | 70.07 | 45.22 | 44.06 | 30.01 | 89.40 |
| | MLAL-PDSF | 51.76 | 55.10 | 35.72 | 77.11 | 58.17 | 55.42 | 41.74 | 83.81 |
| Large Model Methods | MedSAM | 10.18 | 10.28 | 6.10 | 122.97 | 11.25 | 10.53 | 6.68 | 110.74 |
| | UniverSeg (Frangi prompt) | 39.63 | 26.98 | 25.03 | 127.03 | 43.81 | 28.53 | 28.26 | 137.71 |
| | UniverSeg (GT Prompt) | 55.90 | 49.06 | 39.18 | 77.18 | 52.85 | 39.60 | 36.24 | 107.70 |
| Oracle | | 74.28 | 67.00 | 59.48 | 22.87 | 81.61 | 83.70 | 69.59 | 5.98 |

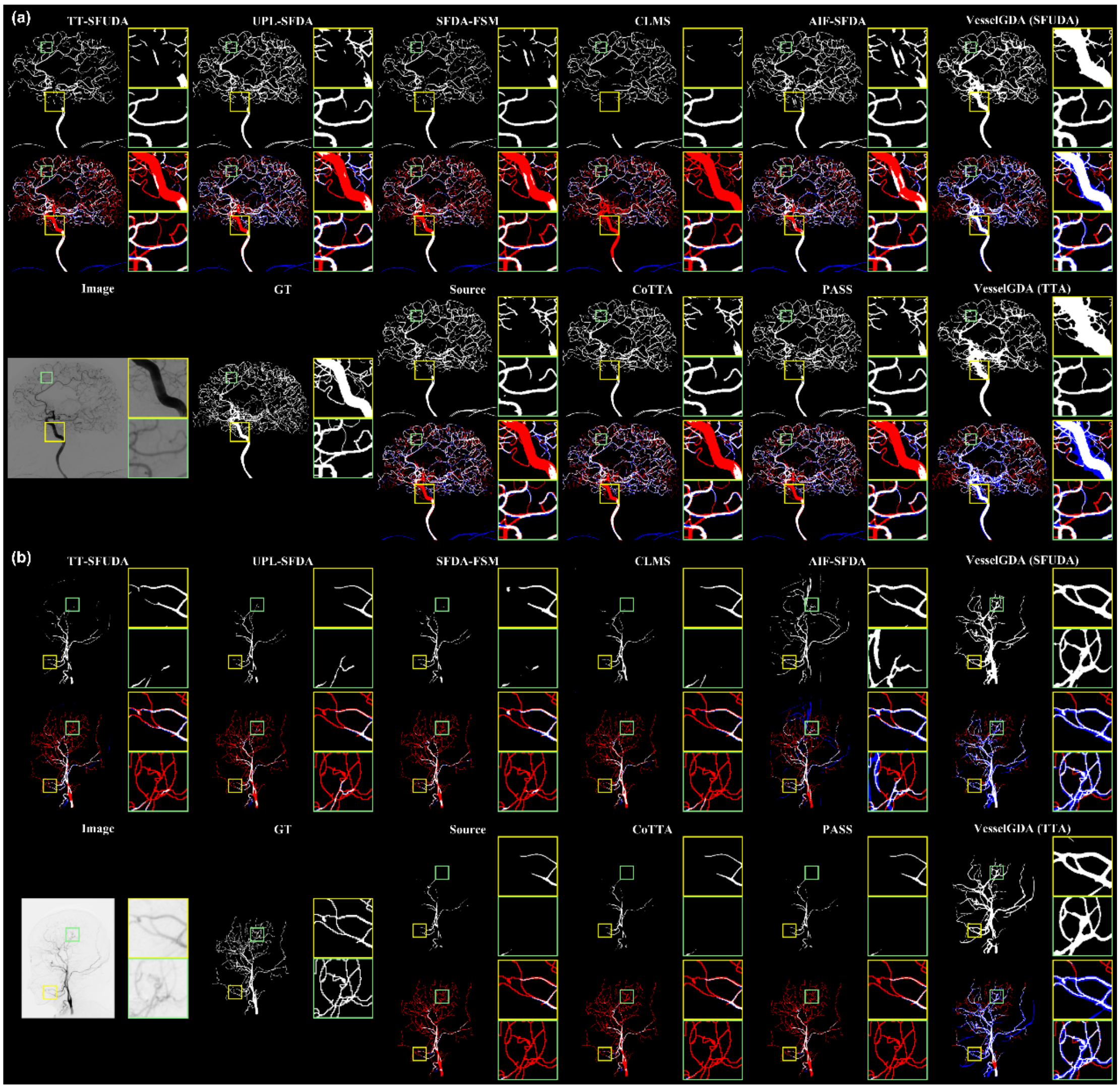

**Fig. 2. Qualitative comparison of DSA vessel segmentation under SFUDA and strict single-case TTA.** Representative cases from (a) DIAS and (b) DSCA are shown, with FIVES as the source domain. In each panel, the upper group shows SFUDA results, and the lower group contains the input image, ground-truth (GT) mask, source-only prediction, and TTA results. For each method, the predicted vessel mask is shown above the corresponding error map, where white, red, and blue indicate true positives, false negatives, and false positives, respectively. Yellow and green boxes mark large-vessel and small-vessel regions, respectively, with magnified views shown to the right.

### *5.1.2* TOF-MRA-to-SNAP-MRA *adaptation*

VesselGDA achieved the best overall performance in the 3D TOF-MRA-to-SNAP-MRA setting under SFUDA, outperforming the strongest competing SFUDA methods across all metrics (72.89% Dice, 69.49% clDice, 58.20% mIoU, and 30.44 HD95; improvements of 1.45 ($p < 0.01$ compared with the strongest competing SFUDA method for each metric), 2.06 ($p < 0.01$), and 1.83 ($p < 0.01$) percentage points in Dice, clDice, and mIoU, respectively, with a 10.65 reduction in HD95, $p < 0.001$; Table 2). Under strict single-case TTA, VesselGDA also outperformed the strongest competing TTA methods in Dice, clDice, and mIoU (72.53% Dice, 69.62% clDice, and 57.72% mIoU; improvements of 3.00 ($p < 0.001$ compared with the strongest competing TTA method for each metric), 4.90 ($p < 0.01$), and 3.64 ($p < 0.001$) percentage points, respectively). Both the SFUDA and TTA versions of VesselGDA surpassed the representative UDA approaches despite requiring no access to source images or annotations during adaptation.

The qualitative results in Fig. 3 show that VesselGDA better preserved peripheral vascular branches while suppressing false-positive responses. Together with the 2D Fundus-to-DSA results, these findings support the generalizability of the hierarchical structure-aware design across both 2D and 3D vascular imaging domains.

Results of Fundus-to-Fundus adaptation are shown in Supplementary Material S4.1 (pp. 8).

**Table 2. Comparative results of TOF-MRA-to-SNAP-MRA vessel segmentation adaptation.** Performance comparison on SNAP-MRA using the CAS 2023 TOF-MRA dataset as the source domain. The best result within each SFUDA or TTA protocol is shown in bold, and the second-best result is underlined. Statistical significance is assessed by Wilcoxon signed-rank test against the best competing SFUDA or TTA method within the corresponding adaptation protocol for each metric. * $p < 0.05$, ** $p < 0.01$, and *** $p < 0.001$.

| Method | SNAP | | | |
| --- | --- | --- | --- | --- |
| | Dice | clDice | mIoU | HD95 |
| Source | 69.50 | 64.60 | 54.05 | 49.85 |
| TT-SFUDA | $\underline{71.44}$ | $\underline{67.43}$ | $\underline{56.37}$ | $\underline{41.09}$ |
| UPL-SFDA | 68.91 | 64.61 | 53.35 | 52.01 |
| SFDA-FSM | 70.35 | 65.14 | 55.11 | 45.74 |
| CLMS | 70.35 | 65.80 | 55.01 | 46.58 |
| AIF-SFDA | 69.63 | 63.89 | 54.22 | 49.84 |
| VesselGDA (SFUDA) | **72.89**** | **69.49**** | **58.20**** | **30.44***** |
| CoTTA | 69.52 | 64.72 | 53.86 | 53.83 |
| PASS | 69.53 | 64.69 | 54.08 | 50.51 |
| VesselGDA (TTA) | **72.53***** | **69.62**** | **57.72***** | **41.68** |
| AdaptSegNet | 70.31 | 65.36 | 55.07 | 46.60 |
| MLAL-PDSF | 70.67 | 65.19 | 55.43 | 45.12 |
| Oracle | **N/A** | **N/A** | **N/A** | **N/A** |

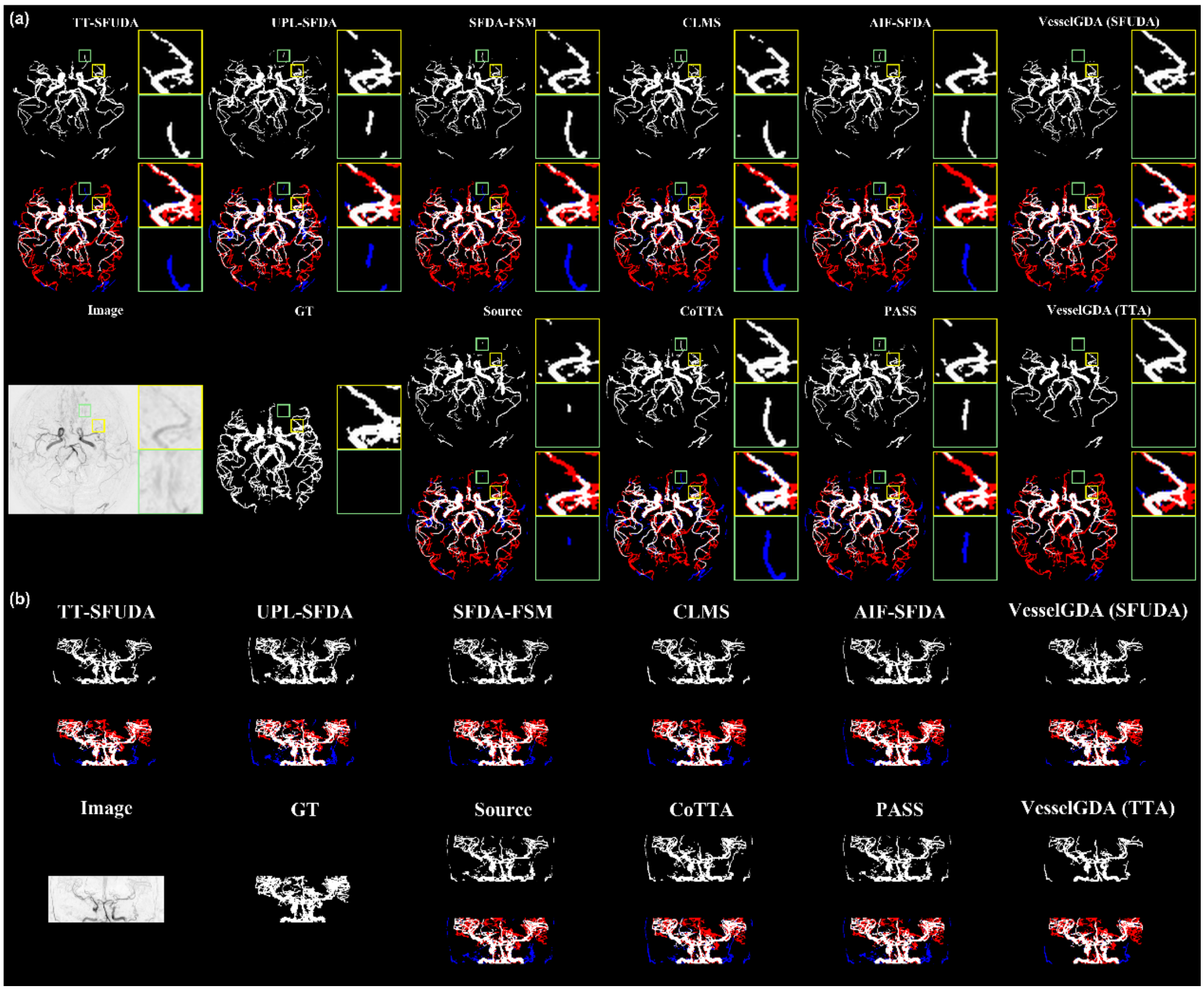

**Fig. 3. Qualitative comparison of intracranial artery segmentation under SFUDA and strict single-case TTA.** A representative SNAP-MRA case is shown, with CAS 2023 TOF-MRA as the source domain. Panels (a) and (b) show axial and coronal maximum-intensity projections of the three-dimensional vessel masks, respectively. The corresponding SNAP-MRA images are displayed as minimum-intensity projections. In each panel, the upper group shows SFUDA results, and the lower group contains the input image, ground-truth (GT) mask, source-only prediction, and TTA results. For each method, the predicted vessel mask is shown above the corresponding error map, where white, red, and blue indicate true positives, false negatives, and false positives, respectively. In (a), yellow and green boxes mark large-vessel and small-vessel regions, respectively, with magnified views shown to the right.

## *5.2 Ablation study*

Table 3 summarizes the ablation results on DIAS and SNAP-MRA, following the two-level hierarchical structure-aware design of VesselGDA. On DIAS, the Tubular-Prior Structure-Based Refinement produced the largest initial gain, increasing Dice from 31.59% to 66.31% and mIoU from 19.36% to 49.90%, demonstrating its effectiveness in restoring reliable vascular support under the severe fundus-to-DSA shift. Local Uncertainty-Weighted Feature Consistency and Pseudo-Label-Guided Local Contrastive Learning further stabilized the dense target-domain representation. Together, these components constitute the first level of the hierarchy, which focuses on vascular backbone stabilization. In contrast, Relational Topology Reasoning provided a pronounced structural benefit, increasing clDice from 60.54% to 66.92% and reducing HD95 from 115.12 to 41.30. This distinct improvement indicates that the second hierarchical level complements dense structural learning by explicitly addressing vascular connectivity and fragmented branches. Combining both levels achieved the best overall performance, quantitatively supporting the proposed hierarchical structure-aware formulation. A similar overall trend was observed in the 3D TOF-MRA-to-SNAP-MRA setting. Because the initial domain gap was smaller, the Frangi prior alone provided only modest improvement; nevertheless, local representation learning and Relational Topology Reasoning progressively improved the segmentation, and the complete hierarchy again achieved the best performance across all metrics. These results indicate that the relative contribution of each structural level varies with domain-shift severity, while the hierarchical organization remains effective across both 2D and 3D vascular imaging settings.

**Table 3. Ablation study of the proposed components in 2D and 3D adaptation settings.** The contribution of each module is evaluated on FIVES-to-DIAS and TOF-to-SNAP adaptation. Checkmarks indicate enabled components, including the baseline adaptation framework (B), Tubular-Prior Structure-Based Refinement (F), Local Uncertainty-Weighted Feature Consistency (L), Pseudo-Label-Guided Local Contrastive Learning (C), and Relational Topology Reasoning (G). The best results are highlighted for each setting.

| Setting | Method | | | | | Dice | clDice | mIoU | HD95 |
|---|---|---|---|---|---|---|---|---|---|
| | B | F | L | C | G | | | | |
| FIVES to DIAS | ✓ | × | × | × | × | 31.59 | 41.31 | 19.36 | 143.02 |
| | ✓ | ✓ | × | × | × | 66.31 | 60.54 | 49.90 | 115.12 |
| | ✓ | ✓ | ✓ | × | × | 67.20 | 60.98 | 50.87 | 116.38 |
| | ✓ | ✓ | ✓ | ✓ | × | 67.20 | 61.04 | 50.87 | 115.92 |
| | ✓ | ✓ | × | × | ✓ | 68.10 | 66.92 | 51.98 | 41.30 |
| | ✓ | ✓ | ✓ | ✓ | ✓ | **69.78** | **67.88** | **53.89** | **34.03** |
| TOF-MRA-to-SNAP-MRA | ✓ | × | × | × | × | 71.63 | 68.02 | 56.59 | 40.81 |
| | ✓ | ✓ | × | × | × | 71.67 | 67.81 | 56.71 | 38.76 |
| | ✓ | ✓ | ✓ | × | × | 72.33 | 68.97 | 57.48 | 36.30 |
| | ✓ | ✓ | ✓ | ✓ | × | 72.58 | 68.79 | 57.80 | 34.24 |
| | ✓ | ✓ | × | × | ✓ | 72.26 | 68.62 | 57.44 | 35.40 |
| | ✓ | ✓ | ✓ | ✓ | ✓ | **72.89** | **69.49** | **58.20** | **30.44** |

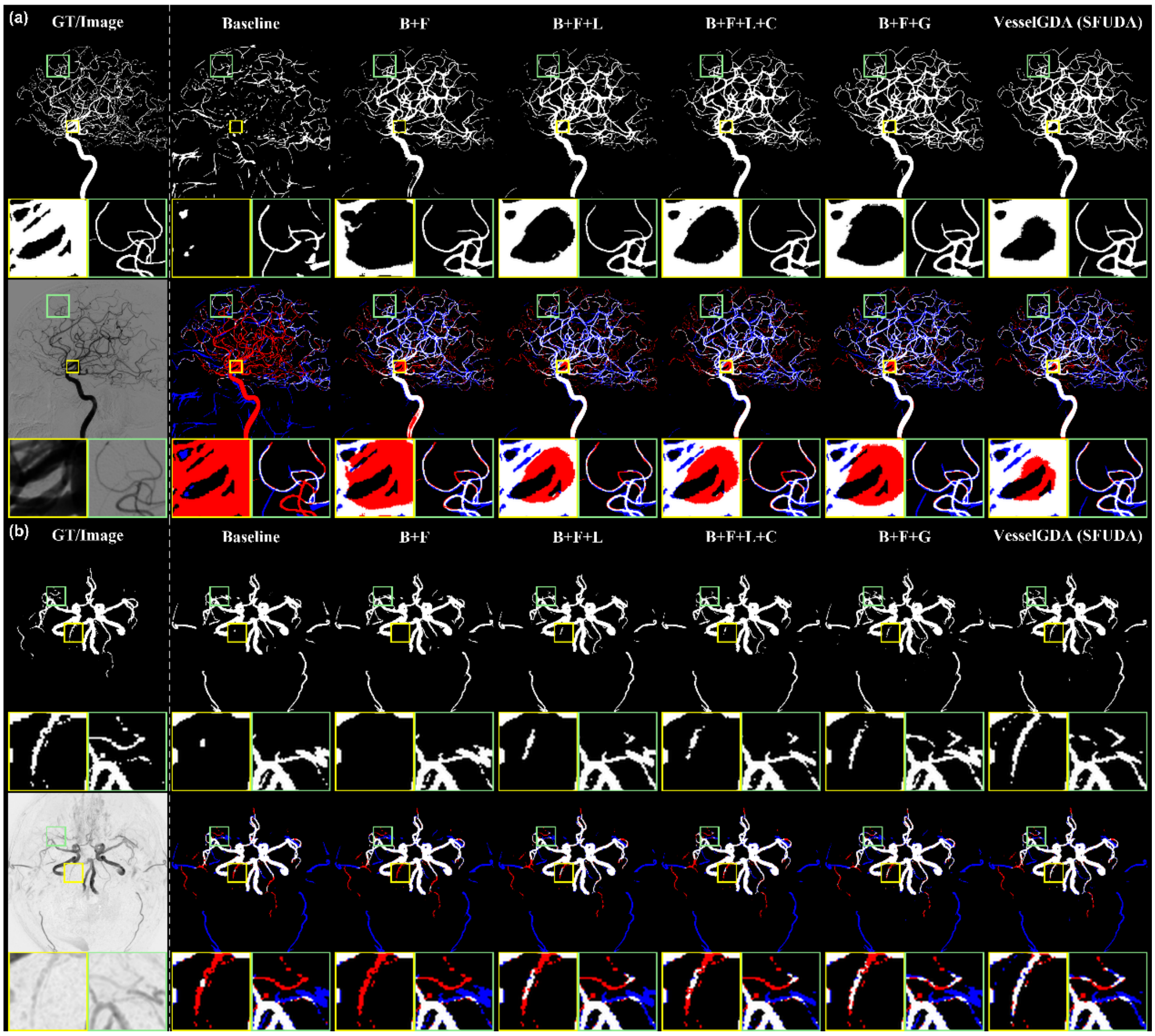

**Fig. 4. Qualitative ablation analysis of the proposed components.** Representative visualization of ablation variants in (a) the FIVES-to-DIAS setting and (b) the TOF-MRA-to-SNAP-MRA setting. For each case, the upper row shows the predicted vessel mask and the lower row shows the corresponding error map, where white, red, and blue indicate true positives, false negatives, and false positives, respectively. Abbreviations: B: baseline adaptation framework, F: Tubular-Prior Structure-Based Refinement, Local Uncertainty-Weighted Feature Consistency (L), Pseudo-Label-Guided Local Contrastive Learning (C), G: Relational Topology Reasoning. Zoomed in results for corresponding boxes are shown under each image.

Fig. 4 further visualizes how the proposed components operate at different levels of the hierarchical framework. In the FIVES-to-DIAS case, the baseline produced fragmented vessels and extensive false positives, whereas the Tubular-Prior Structure-Based Refinement largely recovered the major vascular tree. Local consistency and contrastive learning further reduced discontinuities in the dominant vascular structures. In contrast, introducing Relational Topology Reasoning mainly enhanced small-vessel recovery, complementing the dense-stage improvements in the vascular backbone. The full VesselGDA model jointly reduced trunk discontinuities, missing branches, and false-positive responses. A similar progression was observed in the 3D TOF-MRA-to-SNAP-MRA example. This progression from dense vascular backbone stabilization to topology-guided branch recovery provides qualitative evidence for the hierarchical structure-aware design of VesselGDA.

Additional mechanism analyses in Supplementary Material S4.2 (pp. 9) further examine the two hierarchical levels. A mechanism explanation of the role of GNN in Relational Topology Reasoning is illustrated in Fig. 5. The GNN can assign low vessel probabilities to pseudo-positive nodes that are inconsistent with their surrounding vascular topology, providing more selective structural supervision than direct sparse node supervision. This observation further supports relational topology reasoning as a complementary mechanism for branch-level refinement.

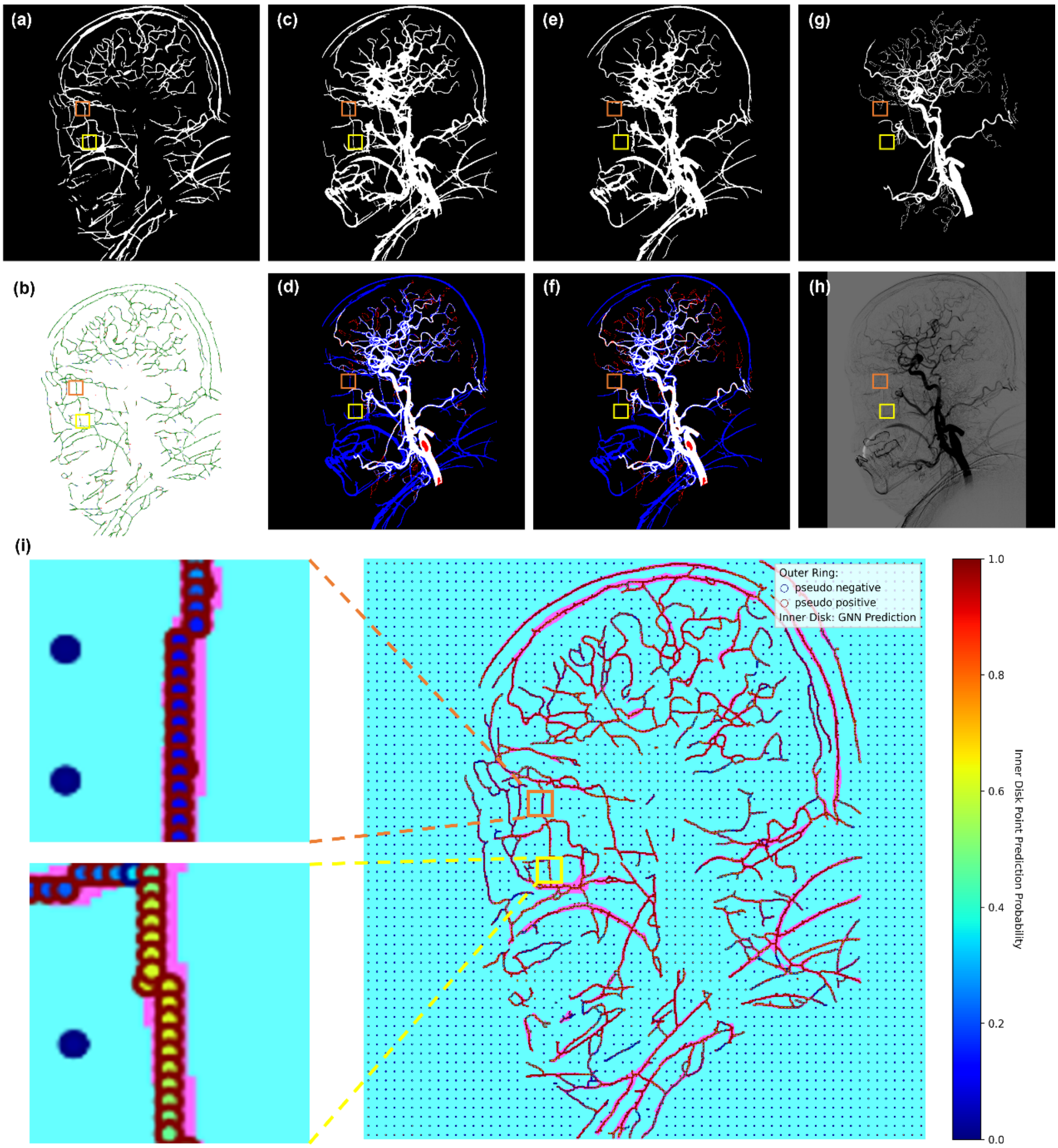

**Fig. 5. Mechanism analysis of Relational Topology Reasoning.** A representative case from DIAS is used to illustrate why Topology Reasoning Teacher is necessary. (a) Initial pseudo label and (b) constructed vessel graph. Graph nodes are sampled from all regions and pseudo-positive or uncertain vessel regions are connected (green lines) according to spatial/topological relationships. Red means negative and blue represents positive in the pseudo label. (c, d) Segmentation result and error map obtained by directly supervising the segmentation network with interpolated pseudo labels at graph node locations. (e, f) Segmentation result and error map of the proposed Relational Topology

Reasoning. (g, h) Ground-truth vessel mask and the corresponding DSA image. In the error maps, white, red, and blue denote true positives, false negatives, and false positives, respectively. (i) Node-level prediction visualization of the GNN branch. The outer circle of each node indicates the interpolated pseudo label value used for direct sparse supervision, while the inner circle indicates the GNN-predicted vessel probability. The zoomed-in regions show that some graph nodes located on pseudo-positive false structures are assigned low vessel probabilities by the GNN after Relational Topology Reasoning, thereby preventing these erroneous pseudo-label from being transferred to the final segmentation network.

### *5.3 Vessel-size-specific Performance Analysis*

To further examine whether the proposed framework improves vessels of different calibers, we conducted a vessel-size-stratified analysis on all target datasets in the two main adaptation settings and reported the results on DIAS as a representative result in Fig. 6, with the remaining datasets reported in Fig. S3 (pp. 17). As shown in Fig. 6, VesselGDA consistently improved both large-vessel and small-vessel metrics. On DIAS (Fig. 6 (b)), VesselGDA achieved clear gains in large-vessel Dice, small-vessel Dice, and residual small-vessel clDice, indicating that the proposed method improves the continuity of major vessels while also enhancing the recovery and topology preservation of thin branches.

The ablation results on DIAS further support the proposed hierarchical design. Introducing the Frangi-based structural prior led to a substantial improvement in large-vessel Dice, confirming its role in providing a reliable vascular backbone under severe domain shift. Adding patch-wise consistency and contrastive learning further stabilized the large-vessel regions evidenced by improvement of large vessel Dice, but their effect on small-vessel Dice and residual small-vessel clDice was limited, suggesting that these modules mainly alleviate large-vessel discontinuities. In contrast, incorporating Relational Topology Reasoning improved the small-vessel metrics, indicating that this module contributes to the recovery of thin and fragmented branches. The full VesselGDA model achieved the best performance on both large-vessel and small-vessel metrics, demonstrating that our hierarchical structure-aware method including Tubular-Prior Structure-Based Refinement, Uncertainty-Aware Structural Learning, and Relational Topology Reasoning provide complementary benefits for vessel adaptation across calibers.

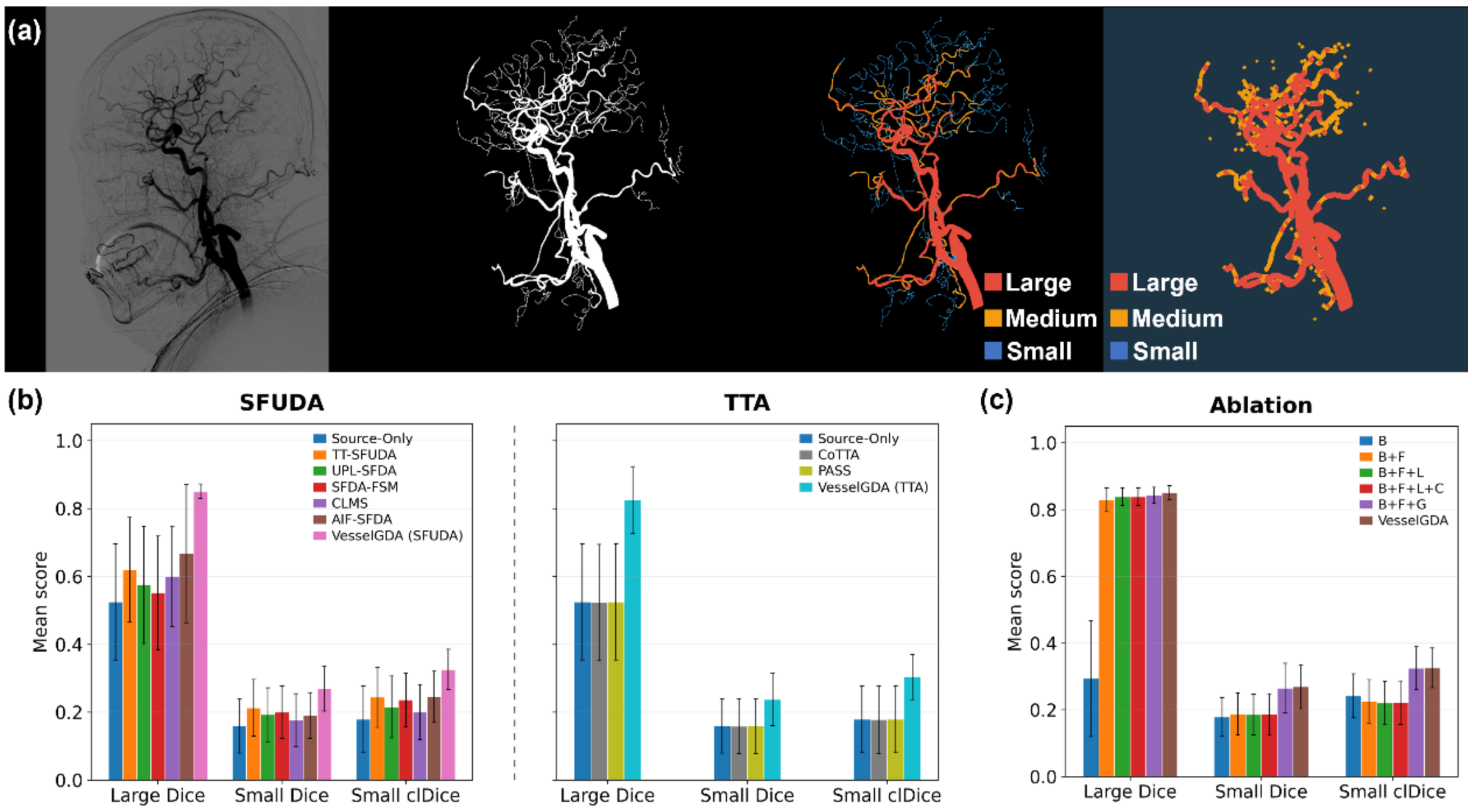

**Fig. 6. Vessel-size-stratified analysis across representative adaptation settings and ablation variants.** (a) Illustration of the ground-truth-defined vessel-size partition on a representative DIAS case, including the original DSA image, vessel annotation, vessel-size stratification, and the corresponding dilated evaluation regions. Large vessels (red), medium-vessel exclusion regions (yellow), and residual thin-vessel regions (blue) were defined from the ground-truth vessel diameter map to avoid method-dependent vessel-width estimation. (b) Vessel-size-stratified comparison with competing methods on DIAS on the SFUDA and TTA settings. (c) Ablation analysis of the proposed components on DIAS. Large-vessel Dice was computed within the dilated large-vessel region, while small-vessel Dice and small-vessel clDice were computed in the residual thin-vessel region after excluding dilated large- and medium-vessel masks. VesselGDA achieved consistent improvements on both large-vessel and small-vessel metrics, with the most pronounced gains observed in the fundus-to-DSA setting. Error bars indicate standard deviation across cases.

## *5.4 Parameter Sensitivity Analysis*

We further analyze the sensitivity of the proposed framework to the weighting coefficient of the Topology Reasoning Distillation weight $\lambda_{\mathrm{TRD}}$. As shown in Fig. 7, the proposed method demonstrates relatively stable performance across a broad range of distillation strengths. Moderate values ($\lambda_{\mathrm{TRD}} = 2 \sim 4$) generally provide the best trade-off between region overlap and topological preservation, yielding improved clDice and reduced HD95 compared with weaker supervision settings. In contrast, excessively large topology supervision ($\lambda_{\mathrm{TRD}} = 8$) leads to noticeable degradation in Dice, mIoU, and HD95, suggesting that overly strong Topology Reasoning Teacher constraints may negatively affect adaptation stability and introduce over-regularization. Overall, these results indicate that the proposed Topology Reasoning Distillation weight $\lambda_{\mathrm{TRD}}$ is robust to moderate hyperparameter variations while benefiting from an appropriate balance between structural reasoning and segmentation optimization.

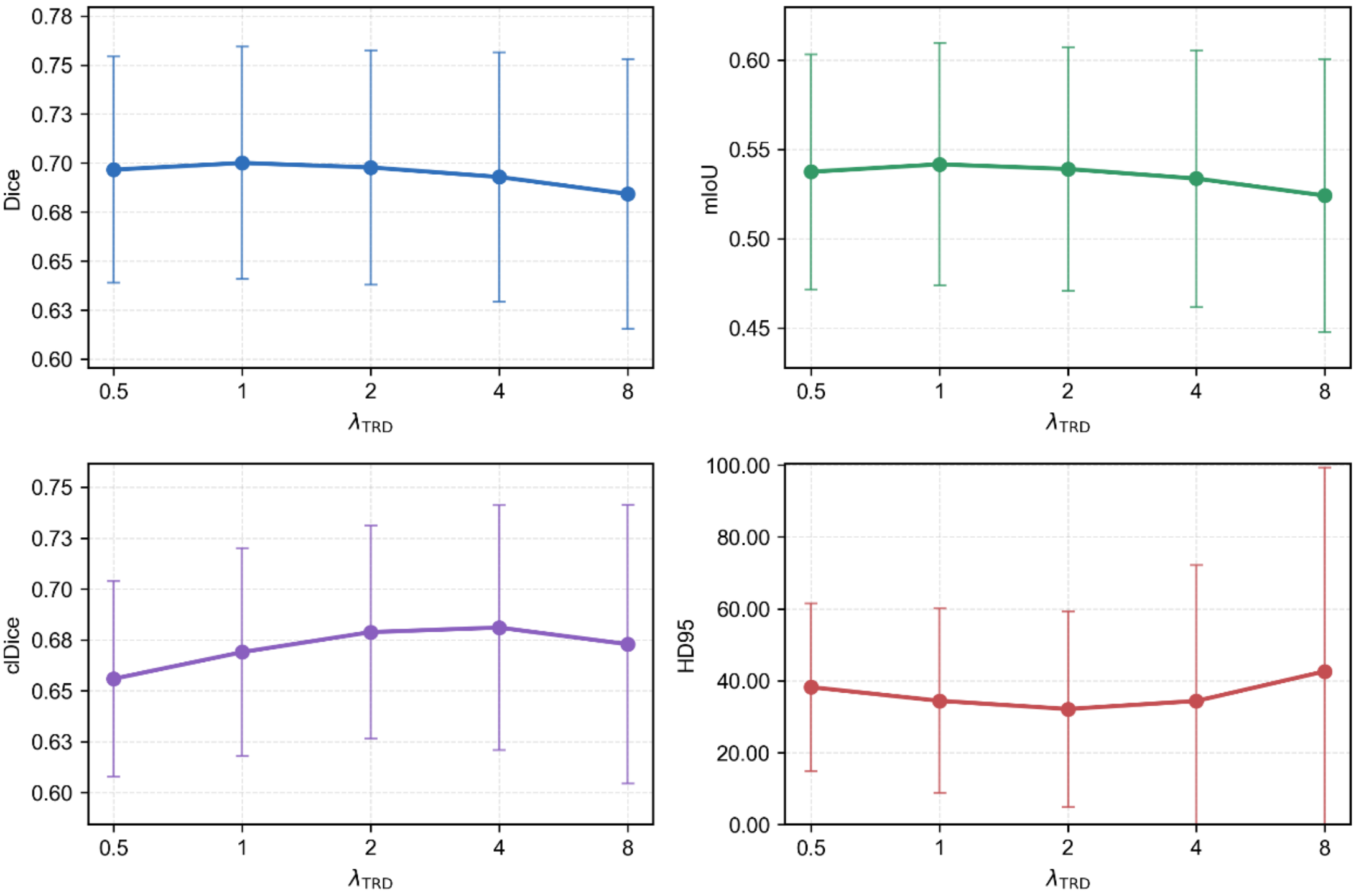

**Fig. 7. Sensitivity analysis of the** Topology Reasoning Distillation weight $\lambda_{\mathrm{TRD}}$ **on the DIAS dataset.** The influence of different topology-guided distillation weights on Dice, mIoU, clDice, and HD95 is evaluated under the fundus-to-DSA adaptation setting. Moderate distillation strengths generally achieve better balance between region-level segmentation accuracy and vascular topology preservation, while excessively large weights lead to performance degradation and increased instability, particularly in HD95.

# 6 Discussion

In this study, we proposed VesselGDA, a hierarchical structure-aware adaptation framework for cross-domain vessel segmentation. Unlike generic domain adaptation methods that mainly address appearance or feature-distribution discrepancies, VesselGDA explicitly targets vessel-specific structural failures, including major-vessel discontinuity, peripheral-branch omission, and isolated vessel-like false positives. The framework organizes adaptation into two complementary levels: Uncertainty-Aware Structural Learning first stabilizes reliable vascular support in the dense image space, followed by Relational Topology Reasoning to recover weak and fragmented branches. Importantly, this design is applicable not only to target-set SFUDA but also to strict single-case TTA, demonstrating that vessel-specific structural adaptation remains effective under different source-free deployment protocols.

The ablation and mechanism analyses support this hierarchical formulation. Tubular-Prior Structure-Based Refinement provides an effective structural anchor when initial target predictions are severely degraded, while Local Uncertainty-Weighted Feature Consistency and Pseudo-Label-Guided Local Contrastive Learning further stabilize vessel-relevant representations under noisy pseudo supervision. Together, these components establish a reliable vascular backbone at the first hierarchical level. Relational Topology Reasoning then plays a complementary role by exploiting structural relations among vessel candidates rather than treating individual predictions independently. Its stronger effect on topology- and boundary-sensitive metrics, together with controlled comparisons against connected-component filtering and direct sparse node supervision, suggests that the improvement cannot be explained by simple post-processing or additional pseudo-label supervision alone. Instead, Topology Reasoning Distillation transfers relational structural information from graph space into the dense CNN. The vessel-size-stratified analysis further supports this division of roles, showing that dense structural learning mainly stabilizes dominant vascular structures, whereas relational reasoning contributes more clearly to thin-vessel and fragmented-branch recovery.

The results under different deployment protocols further demonstrate the flexibility of VesselGDA. Under SFUDA, VesselGDA can exploit an unlabeled target set and achieved the strongest overall performance, particularly under the severe Fundus-to-DSA shift. Under strict single-case TTA, where each target case is adapted independently without access to other target samples, VesselGDA still substantially outperformed representative TTA methods such as CoTTA and PASS. The generally stronger performance of target-set SFUDA on the DSA datasets suggests that target-domain distributional and structural statistics remain valuable when the domain gap is large, whereas single-case TTA provides greater deployment flexibility when only individual target cases are available. VesselGDA also outperformed representative UDA methods despite requiring no access to source images or annotations during adaptation, indicating that access to source data alone may be insufficient when the dominant challenge lies in preserving vascular hierarchy and topology. The limited performance of MedSAM and UniverSeg further indicates that current large pretrained segmentation models have not yet achieved sufficiently reliable direct vessel segmentation on unseen data, underscoring the continued need for vessel-specific target-domain adaptation such as VesselGDA.

VesselGDA further demonstrated consistent effectiveness across different imaging dimensions and degrees of domain shift. The largest improvements were observed in Fundus-to-DSA adaptation, where both image appearance and vascular organization differ substantially between domains. In the 3D TOF-MRA-to-SNAP-MRA setting, the initial source model was considerably stronger and the contribution of individual components was correspondingly more moderate, yet the complete hierarchical framework still achieved the best overall performance. This suggests that the relative contribution of each structural level may vary with domain-shift severity, while the hierarchical organization remains effective across both 2D and 3D vascular imaging. The vessel-size-stratified results are particularly informative because global overlap metrics can be dominated by large vascular trunks and may obscure residual errors in small-vessel segmentation and topology preservation.

From a deployment perspective, the source-free design of VesselGDA is suitable for scenarios in which pretrained segmentation models are transferred across institutions, scanners, protocols, or vascular imaging modalities while the original training data are unavailable. Its ability to operate under either target-set SFUDA or strict single-case TTA further broadens its applicability according to the availability of unlabeled target data. Several limitations remain. First, despite substantial improvements in structural preservation, a gap from fully supervised target-domain training persists, particularly for very fine vascular branches. Second, larger multi-center evaluations and additional vascular imaging modalities are needed to further assess robustness across acquisition conditions. Third, the current evaluation focuses primarily on segmentation quality; future studies should determine whether improved structural preservation translates into more reliable downstream vascular measurements, including vessel caliber, vascular density, branching morphology, and stenosis-related assessment.

# 7 Conclusion

In this work, we proposed VesselGDA, a hierarchical structure-aware framework for source-free cross-domain vessel segmentation under both target-set SFUDA and strict single-case TTA. The framework exploits the structural asymmetry between major and peripheral vessels: uncertainty-aware dense adaptation first stabilizes reliable vascular trunks, while the key Relational Topology Reasoning module explicitly models connectivity among ambiguous vessel candidates to recover thin and fragmented branches that are difficult to resolve through pixel-wise adaptation alone. The resulting topology-aware knowledge is distilled back into the dense segmentation network, enabling efficient inference while preserving structural consistency. Extensive experiments across Fundus-to-DSA, TOF -to-SNAP, and additional Fundus-to-Fundus settings demonstrate consistent improvements over representative source-free adaptation methods. Ablation, mechanism, and vessel-size-stratified analyses further verify the complementary roles of the hierarchical design, with dense structural learning primarily improving major-vessel stability and topology reasoning providing clear benefits for small-vessel recovery and topological preservation. These results establish hierarchical structural adaptation with explicit topology reasoning as an effective strategy for robust vessel segmentation across diverse source-free deployment settings.

# CRediT authorship contribution statement

**Haokun Li:** Writing – review & editing, Writing – original draft, Visualization, Validation, Supervision, Software, Resources, Methodology, Investigation, Funding acquisition, Formal analysis, Data curation, Conceptualization.

**Kaihan Yang:** Resources, Methodology, Formal analysis, Conceptualization.

**Haozhong Sun:** Writing – review & editing, Methodology, Conceptualization.

**Xiaoqi Lin:** Validation, Methodology.

**Diantong Xie:** Writing – review & editing, Visualization.

**Rui Li:** Software, Methodology.

**Yan Li:** Writing – review & editing, Methodology.

**Pengzhou Kang:** Writing – review & editing, Data curation.

**Yongchang Yin:** Writing – review & editing.

**Ziqiao Lei:** Writing – review & editing, Data curation.

**Xiaoming Liu:** Writing – review & editing, Writing – original draft, Visualization, Validation, Supervision, Project administration, Data curation, Investigation, Conceptualization, Funding acquisition.

**Huijun Chen:** Writing – review & editing, Writing – original draft, Visualization, Validation, Supervision, Project administration, Methodology, Investigation, Funding acquisition, Conceptualization.

## Declaration of competing interest

The authors declare that they have no known competing financial interests or personal relationships that could have appeared to influence the work reported in this paper.

## Code availability

Our code is available at https://github.com/XiaogouNaix/VesselGDA

## Data availability

The FIVES, CAS 2023 TOF-MRA, DIAS, DSCA, DRIVE, and AVRDB datasets are available from their original providers under the respective access conditions, as cited in the manuscript and Supplementary Material.

The in-house SNAP-MRA dataset is not publicly available and cannot be shared with external parties because it consists of hospital-internal clinical data subject to institutional access restrictions.

## Declaration of Generative AI and AI-assisted technologies in the writing process

ChatGPT and Codex, both provided by OpenAI, were used to assist with English-language editing, clarification and organization of manuscript descriptions, and preparation of submission documents.

The authors reviewed and revised the assisted text, checked methodological and numerical descriptions against the study records, and verified bibliographic information against original publications or official records. The authors retain responsibility for the scientific decisions, experimental findings, interpretations, and final manuscript content.

## Acknowledgments

This work was supported by Beijing Natural Science Foundation (L252052, L242045, L246019), Natural Science Foundation of Hubei Province (2025AFB479), and Health Commission Foundation of Hubei Province (WJ2025Q070).

# S1 Supplementary Introduction

As illustrated in Fig. S1, domain shifts affect both the appearance of vascular images and the reliability of visual cues for vessel continuity and branching. Three adaptation settings are considered: 2D intra-modality Fundus-to-Fundus adaptation, 2D cross-modality and cross-anatomy Fundus-to-DSA adaptation, and 3D cross-sequence TOF MRA-to-SNAP MRA adaptation. In the Fundus-to-Fundus setting, differences in vessel contrast, background illumination, and vessel-like nonvascular structures can reduce the visibility of thin vessels and lead to peripheral omissions, local discontinuities, and occasional false positives. The Fundus-to-DSA setting additionally introduces differences in imaging modality, anatomical region, vessel scale, and branching layout. Direct source-only transfer consequently exhibits more pronounced structural degradation, including extensive branch omissions, vascular fragmentation, and false-positive responses along background structures.

The TOF MRA-to-SNAP MRA setting introduces a cross-sequence domain shift within 3D intracranial angiography. Although both domains depict intracranial vasculature, their acquisition and contrast mechanisms produce different vessel-to-background contrast and tissue signal distributions. Intensity inversion is applied to SNAP-MRA before model inference and adaptation to make its vessel polarity more compatible with TOF-MRA; however, differences in vascular conspicuity, background appearance, and noise characteristics remain. The direct-transfer result illustrates residual vessel omissions and spurious responses under this cross-sequence shift. Together, these examples motivate structural adaptation that stabilizes reliable vascular support while addressing weak branches and connectivity errors.

# S2 Supplementary Methods

## S2.1 Augmentation-based target prediction aggregation

For each unlabeled target sample $x_t^i$, we generate a set of $K$ transformed views

$$x_{t,k}^i = \mathcal{T}_k(x_t^i), k = 1, \ldots, K,$$

where $\mathcal{T}_k$ denotes a predefined appearance or geometric transformation. The augmentation strategies used for each adaptation setting is summarized in Table S1 (pp. 3). Specifically, seven augmented views are used for the fundus and DSA experiments, whereas four views are used for the volumetric MRA experiments.

Each transformed image is processed by the pretrained source segmentation model $f_{\theta_s}$. For geometric transformations (i.e. rotation and flipping), the resulting prediction is mapped back to the original coordinate system using the inverse transformation $\mathcal{T}_k^{-1}$ When $\mathcal{T}_k$ is not a geometric transformation, $\mathcal{T}_k^{-1}$ denotes an identity transformation. The augmentation-aggregated target prediction is then defined as

$$\bar{p}^i = \frac{1}{K} \sum_{k=1}^{K} \mathcal{T}_k^{-1} \left[ f_{\theta_s} \left( \mathcal{T}_k(x_t^i) \right) \right], \tag{S1}$$

where $\bar{p}_j^i \in [0,1]$ denotes the averaged vessel probability at pixel or voxel $j$.

The initial binary pseudo label is obtained by thresholding the averaged prediction:

$$P_j^i = \mathbb{I}\left( \bar{p}_j^i \geq \tau_p \right), \tag{S2}$$

where $\tau_p = 0.5$ in all experiments.

## S2.2 Local uncertainty estimation

The agreement across augmented predictions is used to identify locally unreliable target predictions. In our implementation, pixels or voxels with intermediate averaged confidence are treated as uncertain:

$$U_j^i = \mathbb{I}\left( \bar{p}_j^i \leq \tau_l \text{ or } \bar{p}_j^i \geq \tau_h \right), \tag{S3}$$

where $U_j^i = 1$ indicates a **confident location** and $U_j^i = 0$ indicates an **uncertain location**. We set $\tau_l = 0.1$ and $\tau_h = 0.9$.

The uncertainty map is used to modulate the strength of target-domain supervision rather than to discard ambiguous regions entirely. This design is particularly important for vessel segmentation because low-confidence responses frequently occur at vessel termini, weak peripheral branches, and low-contrast tubular structures. Treating these regions as hard background may therefore reinforce systematic small-vessel omission.

To preserve potentially missing vessel structures, uncertain pixels with positive aggregated responses may be retained as weak vessel candidates during pseudo-label construction. The exact supervision assigned to confident and uncertain regions is described in Section 3.2.2 of the main manuscript.

## S2.3 Tubular-prior extraction

For each target sample, a Frangi vesselness response is computed as an image-derived structural prior independent of the source-model prediction. For 2D RGB images, a valid field-of-view mask $\Omega^i$ is first obtained by thresholding the image intensity followed by morphological closing. The image is normalized within $\Omega^i$, and the green channel is used for fundus images because it generally provides the strongest vessel–background contrast. For grayscale DSA images and volumetric MRA images, the corresponding single-channel intensity image is directly used.

Multi-scale Frangi filtering is then applied to obtain the vesselness response

$$F^i = \mathrm{Frangi}(x_t^i; \Sigma), \qquad \text{(S4)}$$

where $\Sigma$ denotes the set of filter scales which is [4, 8, 16, 24, 32, 48]. The response is normalized within the valid field of view:

$$\hat{F}_j^i = \frac{F_j^i}{\frac{1}{|\Omega^i|} \sum_{r \in \Omega^i} F_r^i + \epsilon}, j \in \Omega^i, \qquad \text{(S5)}$$

where $\epsilon$ is a small constant for numerical stability.

A binary tubular prior is subsequently obtained as

$$M_{F,j}^i = \mathbb{I}(\hat{F}_j^i \geq \tau_F), \qquad \text{(S6)}$$

where $\tau_F$ is specified for each adaptation setting in Table S2 (pp. 11). The Frangi scales, field-of-view preprocessing, morphological parameters, and threshold values are fixed before target evaluation and are not selected using target annotations.

## S2.4 Graph Construction

### Candidate vessel support

The graph is constructed over a candidate support containing both pseudo-positive and uncertain locations:

$$A^i = \mathbb{I}(\tilde{P}^i > 0.5) \cup \mathbb{I}(\tilde{U}^i < 0.5). \qquad \text{(S7)}$$

The pseudo-positive term supplies vessel candidates supported by the dense segmentor, whereas the uncertain term exposes ambiguous regions that may contain weak or missing branches. In contrast, certain pseudo-negative regions satisfy

$$\tilde{P}_j^i = 0, \tilde{U}_j^i = 1,$$

and are treated as reliable background.

### Grid-based structural anchors

At graph scale $s$, the image is partitioned into non-overlapping cells of size $r_s \times r_s$. One structural anchor is assigned to every cell. Let $\mathcal{C}_k^{(s)}$ denote the $k$-th spatial cell.

The node coordinate is selected according to the following priority:

$$\mathbf{r}_k^{(s)} = \begin{cases} \text{Center}_{\text{ins}}\left(\mathcal{C}_k^{(s)} \cap \{\tilde{P}^i = 1\}\right), & \mathcal{C}_k^{(s)} \cap \{\tilde{P}^i = 1\} \neq \emptyset, \\ \text{Center}_{\text{ins}}\left(\mathcal{C}_k^{(s)} \cap \{\tilde{U}^i = 0\}\right), & \mathcal{C}_k^{(s)} \cap \{\tilde{P}^i = 1\} = \emptyset, \\ & \mathcal{C}_k^{(s)} \cap \{\tilde{U}^i = 0\} \neq \emptyset, \\ \text{Center}\left(\mathcal{C}_k^{(s)}\right), & \text{otherwise.} \end{cases} \tag{S8}$$

Here, $\text{Center}_{\text{ins}}$ denotes the center of the maximal inscribed region within the largest connected component of the selected binary support. In the implementation, this coordinate is obtained from the maximum of the Euclidean distance transform.

The binary node pseudo label $y_k^{(s)}$ and certainty indicator $u_k^{(s)}$ are sampled around $\mathbf{r}_k^{(s)}$ using bilinear interpolation (trilinear in TOF-MRA-to-SNAP-MRA setting) over the surrounding integer coordinates, followed by thresholding at 0.5:

$$y_k^{(s)} = \mathbb{I}\left[\Psi\left(\tilde{P}^i, \mathbf{r}_k^{(s)}\right) > 0.5\right], \tag{S9}$$

$$u_k^{(s)} = \mathbb{I}\left[\Psi\left(\tilde{U}^i, \mathbf{r}_k^{(s)}\right) > 0.5\right], \tag{S10}$$

where $\Psi(\cdot)$ denotes bilinear (trilinear) interpolation from the neighboring pixel coordinates.

## Centerline-enhanced node sampling

Regular grid anchors provide global spatial coverage but may be too sparse for thin and tortuous vessels. We therefore introduce additional nodes along the centerline of the candidate support.

The initial candidate centerline is obtained by skeletonizing $A^i$:

$$S_0^i = \text{Skeletonize}(A^i). \tag{S11}$$

To reduce local fragmentation before node extraction, endpoints belonging to different connected components are optionally linked when their Euclidean distance is smaller than a predefined threshold. In the current 2D implementation, endpoint pairs within 20 pixels are considered, and the connection direction is not explicitly restricted. The centerline support is subsequently dilated and merged with the original candidate support:

$$A_{\text{path}}^i = A^i \cup \text{Dilate}\left(S_0^i\right). \tag{S12}$$

For efficient centerline sampling, $A_{\text{path}}^i$ is downsampled according to graph scale, skeletonized again, and each remaining centerline location is mapped back to the original image coordinate system. These coordinates are appended to the grid-based node set.

For an additional centerline node $v_n$,

$$y_n = \tilde{P}^i(\mathbf{r}_n), u_n = \tilde{U}^i(\mathbf{r}_n). \tag{S13}$$

A special correction is applied to centerline nodes that are pseudo-negative but certain:

$$y_n = 0,\ u_n = 1 \longrightarrow y_n = 0,\ u_n = 0. \tag{S14}$$

This operation prevents centerline-supported negative candidates from being immediately discarded as reliable background. Instead, they are retained as uncertain negative nodes and can be reassessed through topology reasoning.

## Certainty-aware candidate connectivity

Graph edges are constructed only around structurally relevant nodes. A node is considered structurally relevant when it is either pseudo-positive or uncertain:

$$\mathcal{V}_{\mathrm{rel}}^{(s)} = \left\{ v_n^{(s)} \mid y_n^{(s)} = 1 \ \cup \ u_n^{(s)} = 0 \right\}. \tag{S15}$$

Nodes satisfying $y_n = 0, u_n = 1$ are certain negatives. Any candidate edge involving a certain-negative endpoint is removed:

$$(v_m, v_n) \notin \mathcal{E}^{(s)} \text{ if } (y_m = 0, u_m = 1) \ \cup \ (y_n = 0, u_n = 1). \tag{S16}$$

Thus, reliable background nodes remain available as spatial anchors if necessary but do not participate in relational propagation along the candidate vascular graph.

## Vessel-aware fast-marching connectivity

A KD-tree is first constructed over all graph coordinates. For each structurally relevant node $v_m^{(s)}$, candidate neighbors are retrieved within the Euclidean radius

$$\| \mathbf{r}_m^{(s)} - \mathbf{r}_n^{(s)} \|_2 \leq 1.5 r_s. \tag{S17}$$

Spatial proximity alone is insufficient because two candidates may be close in Euclidean space but separated by background. We therefore calculate a fast-marching travel-time distance within the vessel candidate support $A_{\mathrm{path}}^i$.

The propagation speed map is defined as

$$S_j^i = \begin{cases} 1, & A_{\mathrm{path},j}^i = 1, \\ 0.01, & A_{\mathrm{path},j}^i = 0. \end{cases} \tag{S18}$$

Consequently, propagation through candidate vessel regions has low travel cost, whereas paths crossing background are strongly penalized. Starting from node $v_m^{(s)}$, a local fast-marching travel-time map $T_m^{(s)}$ is computed within a window centered at the node. The implementation uses a window size proportional to the graph resolution:

$$3r_s \times 3r_s.$$

A candidate neighbor $v_n^{(s)}$ is retained only when

$$T_m^{(s)}\left(\mathbf{r}_n^{(s)}\right) \leq 5 r_s. \tag{S19}$$

The surviving candidates are ranked by travel time, and at most $K_{\mathrm{max}}$ outgoing edges are retained for each node. In the current implementation,

$$K_{\max} = 5.$$

Finally, edge weight is assigned to each edge with weight defined as

$$w_{mn}^{(s)} = \frac{2r_s}{T_m^{(s)}\left(\mathbf{r}_n^{(s)}\right) + 2r_s}. \tag{S20}$$

This function assigns larger weights to candidate nodes connected through shorter vessel-supported paths

## S3 Supplementary Experiments

### S3.1 Fundus-to-Fundus adaptation

In this setting, we consider a relatively mild domain shift setting within retinal fundus images, where the segmentation target is all visible retinal vessels to make comparisons with existing methods targeting for mild domain shift. The source domain model is trained on the FIVES dataset (Jin et al., 2022) using its official training set containing 600 fundus images. The model is then applied to two public benchmark target domain datasets, including DRIVE dataset (Staal et al., 2004) and AVRDB dataset (Akbar et al., 2017). Although all datasets share the same imaging modality, they differ in acquisition devices, illumination conditions, and annotation styles, thereby introducing a moderate domain shift.

For the DRIVE dataset, we follow the official split consisting of 20 training and 20 test images. For the AVRDB dataset, we adopt the official split with 50 training and 50 test images. To ensure consistent input resolution across datasets, all images are resized to 1024 × 1024. For images with non-square aspect ratios, zero-padding is first applied to obtain a square field of view, followed by resampling. The same ResUNet as in Fundus-to-DSA adaptation was used. In the adaptation stage, the adaptation batch size was 1, and the learning rate was 1e-6 using the Adam optimizer. Other hyperparameters are shown in Table S2.

### S3.2 Prompting Methods of Large Segmentation Models

*MedSAM*

For MedSAM-based vessel segmentation, we adopted a structure-aware point prompting strategy inspired by VesSAM to better represent the sparse and branching topology of vascular structures. Given the ground-truth vessel mask (M), we first extracted its skeleton as $S = \text{Skeleton}(M)$. Bifurcation points were then identified from the skeleton as $B = \{p \in S \mid \deg(p) \geq 3\}$, where $\deg(p)$ denotes the number of connected neighboring skeleton pixels at point $p$. The skeleton was subsequently divided into individual vessel segments $V_i$ according to the detected bifurcations, and the midpoint of each segment was extracted, forming $P = \text{Midpoint}(V_i)$. The union of bifurcation points and segment midpoints, $P^+ = B \cup P$, was provided to MedSAM as positive point prompts. Negative prompts were uniformly sampled from background regions sufficiently distant from the vessel mask to avoid ambiguous points near vessel boundaries. This prompting strategy provides MedSAM with representative structural cues distributed across vessel branches while avoiding the spatial redundancy of densely sampled random points. Since these prompts are derived from the target ground-truth masks, this setting is regarded as an oracle structural prompting configuration and is used only to provide a strong reference for evaluating the vessel segmentation capability of the foundation model.

*UniverSeg*

For UniverSeg, the prompt is an example set consisting of paired support images and support masks. We randomly selected 16 images from the target-domain training split using a fixed random seed and reused the same support set for all query images. Each support and query image was converted to grayscale, normalized to [0, 1], and resized to $128 \times 128$. We evaluated the following two support-mask settings:

1. **Frangi support (target-label-free).** For every support image, we applied the Frangi vesselness filter and binarized its response using a threshold of 7. The resulting vessel pseudo-mask was paired with the corresponding target-domain image to form a support example. This setting uses target-domain images but requires no target-domain manual annotations.
2. **Ground-truth support (target-label-assisted).** Following the inference-time adaptation mechanism proposed in the original UniverSeg formulation, each support image was paired with its manual vessel annotation. This setting therefore assumes access to labeled target-domain support examples and serves as a favorable few-shot reference rather than a source-free adaptation method. Importantly, only labels from the target-domain training split were used; the ground-truth mask of the query image was never provided to the model.

For both settings, the pretrained UniverSeg model was used without fine-tuning or parameter updating. The model jointly received a query image and the 16 image–mask support pairs. Its output logits were converted to probabilities using a sigmoid function, bilinearly resized to the original image resolution, and thresholded at 0.5 to obtain the final binary vessel segmentation. The support-image sampling, preprocessing, model weights, and post-processing were identical between the two settings, such that their only difference was whether the support masks were obtained automatically from Frangi responses or from manual target-domain annotations.

## S3.3 Mechanism Analysis

To further validate the design of the proposed modules, we perform additional controlled studies on the DIAS DSA dataset. First, to justify the use of patch-wise consistency, we compare it with a global consistency formulation under the same setting. This comparison isolates the effect of locality in enforcing feature alignment, particularly for thin and discontinuous vessel structures. Second, to analyze the role of the graph-based module, we design three variants. To further analyze the effectiveness of the proposed topology-aware design, we conduct several controlled variants focusing on the graph-based module. In the first variant, the proposed GNN-based distillation is replaced with a simple connected-component filtering strategy, where only major connected vessel structures are preserved. This experiment is designed to determine whether the observed improvement originates from explicit topology modeling rather than heuristic connectivity-based post-processing. In the second variant, instead of performing Relational Topology Reasoning, we directly enhance the segmentation prediction through a simple union operation with either the initial pseudo label or the prediction generated by a model additionally optimized with a clDice objective. This setting aims to examine whether the performance gain can be attributed merely to increased connectivity or centerline preservation, rather than topology-aware feature reasoning. In the third variant, we remove the GNN prediction and distillation process entirely and directly supervise the segmentation network using interpolated pseudo labels sampled at graph node locations. By eliminating graph-based relational modeling while preserving sparse node-level supervision, this experiment isolates the contribution of topology-aware reasoning and evaluates whether the improvement arises from the proposed distillation mechanism itself or simply from sparse structural supervision.

## S3.4 Detailed Construction Methods of Large and Small Vessel Masks

For each ground-truth mask, we extracted the vessel centerline and estimated the local vessel diameter from the Euclidean distance transform. Diameters of non-centerline vessel pixels were assigned from their nearest centerline points. Large vessels were defined as pixels with diameters above the 70th percentile of the dataset-specific diameter distribution, while small vessels were defined as those below the 50th percentile. For DIAS and DSCA, the large-vessel threshold was set to the 80th percentile due to the more imbalanced vessel-scale distribution dominated by large arterial trunks. To avoid method-dependent vessel-width estimation, these regions were defined only from the ground truth and fixed for all methods. The large-vessel region was dilated by 5 pixels for local Dice evaluation. The medium-vessel region was also dilated by 5 pixels and excluded from the residual thin-vessel evaluation region, where Dice and clDice were computed to assess small-vessel segmentation and topology preservation.

# S4 Supplementary Results

## S4.1 Fundus-to-Fundus Adaptation

VesselGDA achieved the best overall performance on both fundus target datasets (Table S4). On AVRDB, VesselGDA reached 73.00% Dice, 79.27% clDice, and 57.62% mIoU, outperforming the strongest competing SFUDA method by 1.86, 1.43, and 2.33 percentage points, respectively. On DRIVE, VesselGDA achieved 80.33% Dice, 82.61% clDice, and 67.24% mIoU, with corresponding improvements of 0.27, 0.64, and 0.31 percentage points over the best competing SFUDA results. VesselGDA also consistently outperformed the representative UDA methods despite requiring no source-domain data during adaptation. Although its HD95 was not the best among SFUDA methods, the overall improvements in Dice, clDice, and mIoU demonstrate that the proposed structural adaptation remains effective under the relatively mild intra-modality fundus domain shifts. Under the single-case TTA setting, VesselGDA also maintained strong performance, achieving 72.94% and 79.74% Dice on AVRDB and DRIVE, respectively.

Fig. S2 provides qualitative comparisons on representative cases from AVRDB and DRIVE. Consistent with the quantitative results, the source-only model exhibited two typical degradation patterns after direct transfer to the target domains: discontinuities in large vessels and loss of thin peripheral branches. These errors reflect the domain shift between FIVES and the target fundus datasets and highlight the necessity of target-domain structural adaptation. Existing SFUDA methods alleviated part of these errors, but fragmented large-vessel predictions and missed small vessels remained common, as indicated by the zoomed-in regions in the error maps. In contrast, VesselGDA recovered more complete vascular trees across both datasets. These qualitative observations are consistent with the design of our hierarchical structural learning strategy, which first stabilizes reliable large-vessel structures and then promotes the recovery of small vessels. Overall, VesselGDA reduced false-negative errors in challenging vessel regions while maintaining limited false-positive responses, suggesting improved thin-vessel sensitivity and robustness to local background variations.

## S4.2 Mechanism Analysis

To further examine the design choices of the proposed framework, we conducted additional mechanism analyses on DIAS, where the domain gap between fundus images and DSA is particularly severe. These experiments were designed to answer two questions: whether local consistency is more suitable than global consistency for Uncertainty-Aware Structural Learning, and whether the improvement of the Relational Topology Reasoning comes from explicit topology modeling rather than simple post-processing or sparse supervision.

First, we compared the proposed patch-wise consistency with a global consistency formulation under the same Tubular-Prior Structure-Based Refinement setting. As shown in Table S5, global consistency achieved 66.48% Dice, 60.01% clDice, 50.07% mIoU, and 115.34 HD95, failing to outperform the baseline without consistency. Replacing it with patch-wise consistency successfully improved Dice to 67.20%, clDice to 60.98%, and mIoU to 50.87%. This suggests that enforcing consistency locally is more suitable for vascular segmentation than applying a global constraint over the whole image. This result can be explained by the sparsity of vascular structures. Since vessels occupy only a small portion of the image, global consistency tends to be dominated by abundant background pixels and relatively stable large-vessel regions. Although uncertainty-based pixel weighting was adopted, its effect may still be diluted when the loss is computed over the entire image, because stable pixels remain overwhelmingly more numerous than uncertain vessel regions. Patch-wise consistency mitigates this issue by localizing the constraint to vessel-relevant regions and assigning greater importance to uncertain areas within each patch, thereby better focusing adaptation on local vessel discontinuities and ambiguous thin branches. Adding contrastive learning slightly further improved clDice to 61.04%, indicating that local discriminative feature regularization can further stabilize vessel/background separation.

We then analyzed whether the Relational Topology Reasoning module could be replaced by simpler alternatives. Starting from the model with Frangi-based structural prior, patch-based feature consistency and pseudo-label-based contrastive learning, connected-component filtering substantially reduced HD95 from 115.92 to 44.05 and improved Dice from 67.20% to 69.45%, confirming that removing isolated components is beneficial for reducing gross structural outliers. However, its clDice remained clearly lower than that of the full model, and HD95 was still higher than VesselGDA. This indicates that the final improvement cannot be attributed solely to heuristic connected-component filtering. To further examine this issue, we additionally applied the same connected-component filtering strategy to representative competing methods on DIAS and DSCA; as reported in Table S7, this post-processing improved some boundary-related errors but did not close the performance gap between competing methods and VesselGDA. Variants that merged connected components with pseudo labels or with clDice-optimized predictions also failed to match the full model. In particular, union with pseudo labels degraded Dice and mIoU to 63.64% and 47.26%, suggesting that directly retaining additional pseudo-labeled structures may introduce noisy or disconnected false positives rather than recover reliable vessels. Union with the clDice-optimized result improved clDice to 65.83% and HD95 to 39.87, but still underperformed the proposed method, indicating that connectivity-oriented post-processing alone cannot fully model the hierarchical vascular structure.

Finally, we replaced the proposed Topology Reasoning Distillation with direct sparse supervision at graph node locations. This variant still remained inferior to the full VesselGDA model in all four metrics, suggesting its inferior performance. The additional gain from the topology reasoning teacher therefore reflects relational reasoning beyond independent point-wise supervision. This comparison suggests that the benefit of the graph branch does not merely come from using sparse node locations as additional supervision. Instead, the Topology Reasoning Teacher provides structural reasoning over the vessel graph and transfers topology-aware predictions to the dense segmentation network through distillation. These controlled experiments demonstrate the necessity and non-trivial contribution of the proposed Topology Reasoning Distillation module, supporting the central hierarchical structure-aware design of VesselGDA: stabilizing the main vascular structure with vessel priors and local regularization, and then recovering fine vascular branches through explicit topology-aware distillation.

**Table S1. Augmentation Strategies.** Augmentations 1-7 refer to augmentations adopted in the pseudo label generation stage. Augmentation Contrastive refers to the augmentation adopted in the patch-based feature consistency and pseudo-label-based contrastive learning stages. “Grayscale” indicates converting RGB image to three-channel grayscale image.

| Augmentation | Fundus-to-fundus | Fundus-to-DSA | TOF-MRA to SNAP-MRA |
|---|---|---|---|
| Augmentation 1 | Rotate 90° + Grayscale | Rotate 90° | Random Motion |
| Augmentation 2 | Rotate 180° | Rotate 180° | Random Ghosting |
| Augmentation 3 | Rotate 270° + Grayscale | Rotate 270° | Random Bias Field |
| Augmentation 4 | Horizontal Flip | Horizontal Flip | Random Blur |
| Augmentation 5 | Vertical Flip + Grayscale | Vertical Flip | - |
| Augmentation 6 | Horizontal + Vertical Flip | Horizontal + Vertical Flip | - |
| Augmentation 7 | Grayscale | Grayscale | - |
| Augmentation Contrastive | Grayscale | Bezier Curve | Random Flip |

**Table S2. Hyperparameters in our experiment settings.** CC denotes connected component.

| Hyperparameter | Fundus-to-fundus | | Fundus-to-DSA | | TOF-to-SNAP |
|---|---|---|---|---|---|
| | AVRDB | DRIVE | DIAS | DSCA | SNAP |
| Graph Side $r_s$ | 16,32 | | 16,32 | | 12,24 |
| $\lambda_{sup}$ (Eq. 2) | 0.01 | | 0.01 | 0.001 | 0.01 |
| $\lambda_{ent}$ (Eq. 2) | 1 | | | | |
| $\lambda_{loc}$ (Eq. 2) | 2 | | 2 | | 1 |
| $\lambda_{ctr}$ (Eq. 2) | 0.5 | | 0.1 | | 0.05 |
| $\alpha_{\text{fg}}$ (Eq. 5) | 3 | | | | |
| $\alpha_{\text{unc}}$ (Eq. 5) | 2 | | | | |
| $\lambda_c$ (Eq. 9) | 1 | | | | |
| $\lambda_u$ (Eq. 9) | 1 | | | | |
| $\lambda_{ge}$ (Eq. 15) | 1 | | | | |
| $\omega_{\text{thin}}$ (Eq. 21) | 4 | | | | |
| $\omega_{\text{thick}}$ (Eq. 21) | 0.3 | | | | |
| $\tau_d$ (Eq. 21) | 5 | | | | |
| $\lambda_{\text{teacher}}$ (Eq. 22) | 0.3 | | 0.3 | | 0.03 |
| $\lambda_{\text{TRD}}$ (Eq. 22) | 2 | | | | |
| $\tau_F$ (Eq. S6) | 0.5 | | 7 | | 0.5 |
| CC Thres $T$ | 50 | | 10000 | | 50 |
| Total Epochs | 28 | 28 | 85 | 55 | 23 |
| $e_t$ (Eq. 15) | 20 | 20 | 60 | 40 | 20 |

**Table S3. Detailed Definitions of all metrics.** $P$ and $G$ denote the predicted and ground-truth vessel segmentation masks, respectively, and $|\cdot|$ denotes the number of pixels or voxels. $S(P)$ and $S(G)$ represent the centerlines of $P$ and $G$ computed by morphological thinning, implemented by the Zhang–Suen algorithm for 2D masks and Lee’s algorithm for 3D masks. $\partial P$ and $\partial G$ denote their boundary point sets. Dice and IoU measure region-level overlap between $P$ and $G$. $Q_{95}$ denotes the $95^{th}$ percentile.

| Metric | Definition |
| --- | --- |
| Dice | $\mathrm{Dice}(P,G)=\frac{2\lvert P\cap G\rvert}{\lvert P\rvert+\lvert G\rvert}$ |
| mIoU | $\mathrm{IoU}(P,G)=\frac{\lvert P\cap G\rvert}{\lvert P\cup G\rvert}$ |
| clDice | $\mathrm{clDice}(P,G)=\frac{2T_{\mathrm{prec}}(P,G)T_{\mathrm{sens}}(P,G)}{T_{\mathrm{prec}}(P,G)+T_{\mathrm{sens}}(P,G)}$<br>Where,<br>$T_{\mathrm{prec}}(P,G)=\frac{\lvert S(P)\cap G\rvert}{\lvert S(P)\rvert}$<br>$T_{\mathrm{sens}}(P,G)=\frac{\lvert S(G)\cap P\rvert}{\lvert S(G)\rvert}$ |
| HD95 | $\mathrm{HD95}(P,G)=\max\{h_{95}(\partial P,\partial G),h_{95}(\partial G,\partial P)\}$<br>Where,<br>$h_{95}(A,B)=Q_{95}\left(\left\{\min_{b\in B}\lVert a-b\rVert_2 \mid a\in A\right\}\right)$ |

**Table S4. Comparative results of fundus-to-fundus vessel segmentation adaptation.** Performance comparison on AVRDB and DRIVE using FIVES as the source domain. The best result within each SFUDA or TTA protocol is shown in bold, and the second-best result is underlined. Statistical significance is assessed by Wilcoxon signed-rank test against the best competing SFUDA/TTA method for each metric. * $p < 0.05$, ** $p < 0.01$, and *** $p < 0.001$.

| Method | | AVRDB | | | | DRIVE | | | |
| --- | --- | --- | --- | --- | --- | --- | --- | --- | --- |
| | | Dice | clDice | mIoU | HD95 | Dice | clDice | mIoU | HD95 |
| Source | | 68.23 | 74.95 | 51.90 | 24.16 | 78.59 | 80.22 | 64.93 | 20.27 |
| SFUDA Methods | TT-SFUDA | $\underline{71.14}$ | $\underline{77.84}$ | $\underline{55.29}$ | 18.75 | $\underline{80.06}$ | $\underline{81.97}$ | $\underline{66.93}$ | 16.00 |
| | UPL-SFDA | 68.23 | 74.94 | 51.89 | 24.16 | 78.58 | 80.21 | 64.93 | 20.26 |
| | SFDA-FSM | 70.26 | 77.25 | 54.24 | **14.20** | 78.33 | 79.10 | 64.47 | 27.41 |
| | CLMS | 70.01 | 76.66 | 53.96 | 21.27 | 79.27 | 81.21 | 65.89 | 17.45 |
| | AIF-SFDA | 68.13 | 75.57 | 51.72 | $\underline{16.32}$ | 76.87 | 80.84 | 62.57 | **15.53** |
| | VesselGDA (SFUDA) | **73.00***** | **79.27***** | **57.62***** | 22.55 | **80.33** | **82.61***** | **67.24** | $\underline{15.93}$ |
| TTA Methods | CoTTA | 68.15 | 74.88 | 51.81 | $\underline{24.29}$ | 78.56 | 80.19 | 64.89 | 20.33 |
| | PASS | $\underline{68.21}$ | $\underline{74.93}$ | $\underline{51.88}$ | **24.25** | $\underline{78.58}$ | $\underline{80.21}$ | $\underline{64.92}$ | $\underline{20.30}$ |
| | VesselGDA (TTA) | **72.94***** | **79.11***** | **57.56***** | 24.55 | **79.74**** | **81.50***** | **66.46**** | **19.80** |
| UDA Methods | AdaptSegNet | 68.31 | 75.00 | 51.99 | 24.34 | 78.71 | 80.32 | 65.10 | 19.93 |
| | MLAL-PDSF | 68.76 | 75.09 | 52.49 | 25.92 | 78.97 | 80.33 | 65.43 | 20.50 |
| Oracle | | 73.97 | 81.82 | 58.81 | 12.32 | 80.25 | 81.42 | 67.14 | 13.65 |

**Table S5. Effect of local consistency formulation on DIAS.** Abbreviations: B: baseline, F: Tubular-Prior Structure-Based Refinement.

| Method | Dice | clDice | mIoU | HD95 |
| --- | --- | --- | --- | --- |
| B+F | 66.31 | 60.54 | 49.90 | 115.1204 |
| B+F+Global Consistency (with weighting) | 66.48 | 60.01 | 50.07 | 115.3389 |
| B+F+Patch-wise Consistency | 67.20 | 60.98 | 50.87 | 116.3773 |
| B+F+Patch-wise Consistency+Contrastive | 67.20 | 61.04 | 50.87 | 115.9219 |

**Table S6. Controlled analysis of topology modeling on DIAS.** Abbreviations: B: baseline adaptation framework, F: Tubular-Prior Structure-Based Refinement, L: Local Uncertainty-Weighted Feature Consistency, C: Pseudo-Label-Guided Local Contrastive Learning.

| Method | Dice | clDice | mIoU | HD95 |
| --- | --- | --- | --- | --- |
| B+F+L+C | 67.20 | 61.04 | 50.87 | 115.9219 |
| +Connected-component filtering (CCF) | 69.45 | 64.95 | 53.52 | 44.0549 |
| +CCF+Union with pseudo labels | 63.64 | 64.72 | 47.26 | 72.5709 |
| +CCF+Union with clDice-optimized result | 68.30 | 65.83 | 52.20 | 39.8665 |
| +CCF+Sparse node supervision without GNN distillation | 67.50 | 67.63 | 51.40 | 34.8377 |
| + CCF+GNN distillation (Ours) | **69.78** | **67.88** | **53.89** | **34.0296** |

**Table S7. Comparative results of fundus-to-DSA vessel segmentation adaptation after connected components filtering (CCF).** Same CCF operations as our method have been performed on each baseline. Performance comparison on DIAS and DSCA using FIVES as the source domain. The best SFUDA results are in bold while the second best results are underlined.

| Method | DIAS | | | | DSCA | | | |
| --- | --- | --- | --- | --- | --- | --- | --- | --- |
| | Dice | clDice | mIoU | HD95 | Dice | clDice | mIoU | HD95 |
| Source | 28.77 | 39.98 | 18.83 | 242.88 | 19.85 | 35.17 | 12.89 | 185.78 |
| TT-SFUDA | 46.46 | 53.51 | 31.98 | 139.48 | 45.07 | 48.31 | 31.53 | 147.40 |
| UPL-SFDA | 36.97 | 47.94 | 24.76 | 169.87 | 40.09 | 42.00 | 27.45 | 155.11 |
| SFDA-FSM | 36.96 | 49.62 | 24.77 | 145.13 | 28.87 | 37.65 | 19.22 | 170.40 |
| CLMS | 47.64 | 50.90 | 32.29 | 138.03 | 46.43 | 44.61 | 32.09 | 147.38 |
| AIF-SFDA | 54.21 | 62.44 | 39.50 | 60.67 | 45.88 | 43.62 | 30.95 | 137.79 |
| VesselGDA (SFUDA) | **69.78** | **67.88** | **53.89** | **34.03** | **64.88** | **70.72** | **48.40** | **47.51** |
| CoTTA | 28.62 | 39.76 | 18.72 | 244.44 | 19.64 | 34.76 | 12.73 | 189.30 |
| PASS | 28.76 | 39.97 | 18.82 | 242.88 | 16.62 | 35.84 | 10.72 | 186.75 |
| VesselGDA | **65.27** | **64.28** | **49.25** | **87.88** | **58.62** | **63.91** | **41.92** | **77.45** |

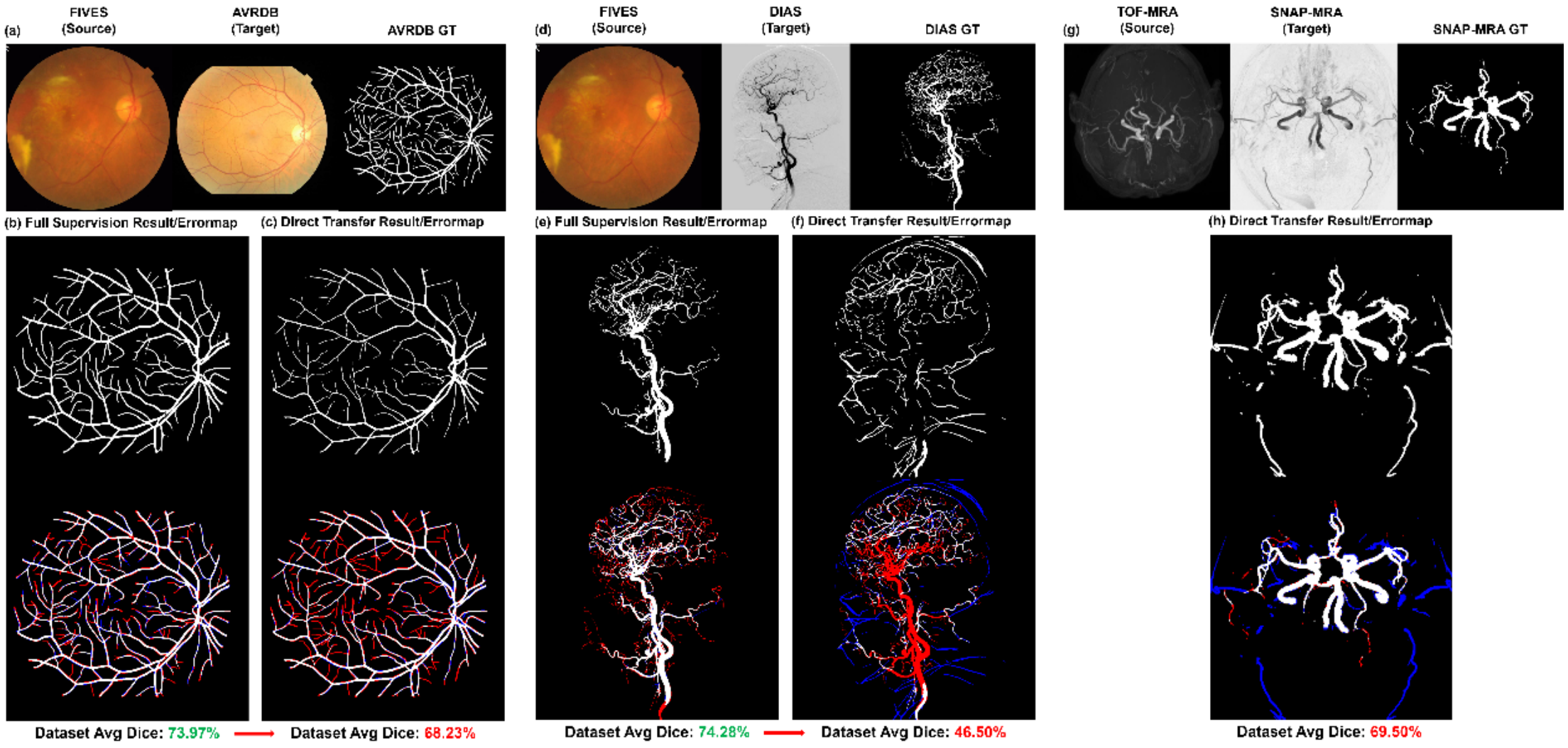

**Fig. S1. Representative domain shifts and structural degradation under direct source-only transfer in vessel segmentation.** Three adaptation settings are shown: (a–c) 2D intra-modality Fundus-to-Fundus adaptation from FIVES to AVRDB, (d–f) 2D cross-modality and cross-anatomy Fundus-to-DSA adaptation from FIVES to DIAS, and (g–h) 3D cross-sequence TOF MRA-to-SNAP MRA adaptation. Panels (a), (d), and (g) show representative source-domain images, target-domain images, and target-domain ground-truth vessel masks. Panels (b) and (e) show fully supervised target-domain reference results, whereas panels (c), (f), and (h) show direct source-only transfer results without target-domain adaptation. Corresponding error maps are displayed below the segmentation results, with white, red, and blue indicating true positives, false negatives, and false positives, respectively. The MRA panels provide 2D visualizations of 3D volumetric data; MRA adaptation and evaluation are performed in 3D. The SNAP-MRA image in (g) is displayed before intensity inversion to illustrate its original contrast, whereas intensity-inverted SNAP-MRA images are used as model inputs for direct transfer and adaptation. A fully supervised SNAP-MRA reference is not reported because complete target-domain training annotations are unavailable; the available target test annotations are used exclusively for evaluation. Dice values below the panels are averages over the corresponding target test sets.

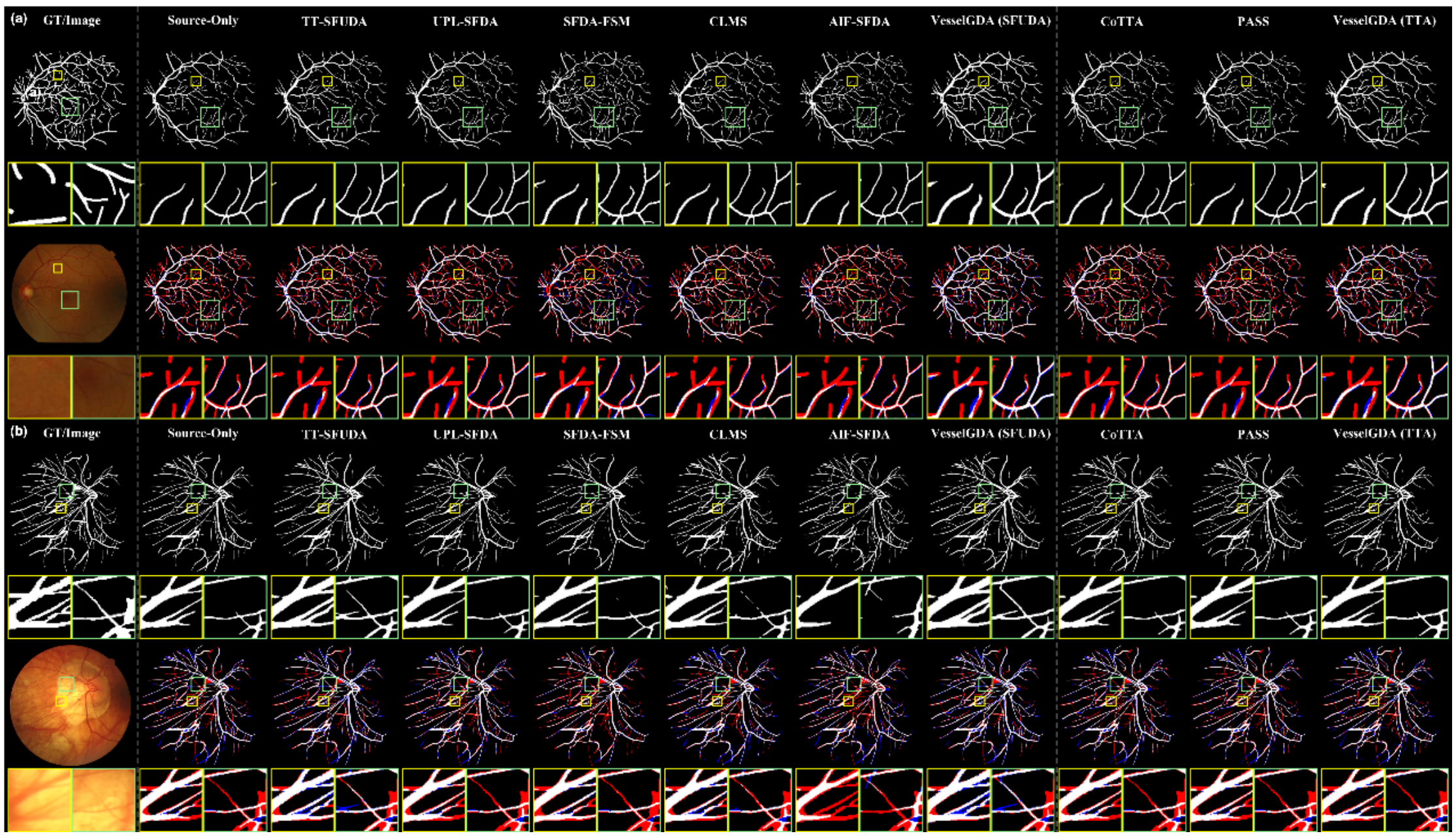

**Fig. S2. Qualitative comparison of fundus vessel segmentation results under source-free domain adaptation.** Representative cases are shown from (a) AVRDB and (b) DRIVE, with FIVES used as the source domain. For each case, the first column shows the ground truth vessel mask and the corresponding fundus image, followed by segmentation results from the source-only model, competing SFUDA methods, and the proposed VesselGDA. Error maps are shown below each segmentation result, where white denotes true positives, red denotes false negatives, and blue denotes false positives. Zoomed in results are shown under each image.

**Fig. S3. Supplementary Vessel-size-stratified analysis across representative adaptation settings and ablation variants.** (a-b) Vessel-size-stratified comparison with competing methods on DSCA and SNAP-MRA, respectively. (d) Ablation analysis of the proposed components on SNAP-MRA.

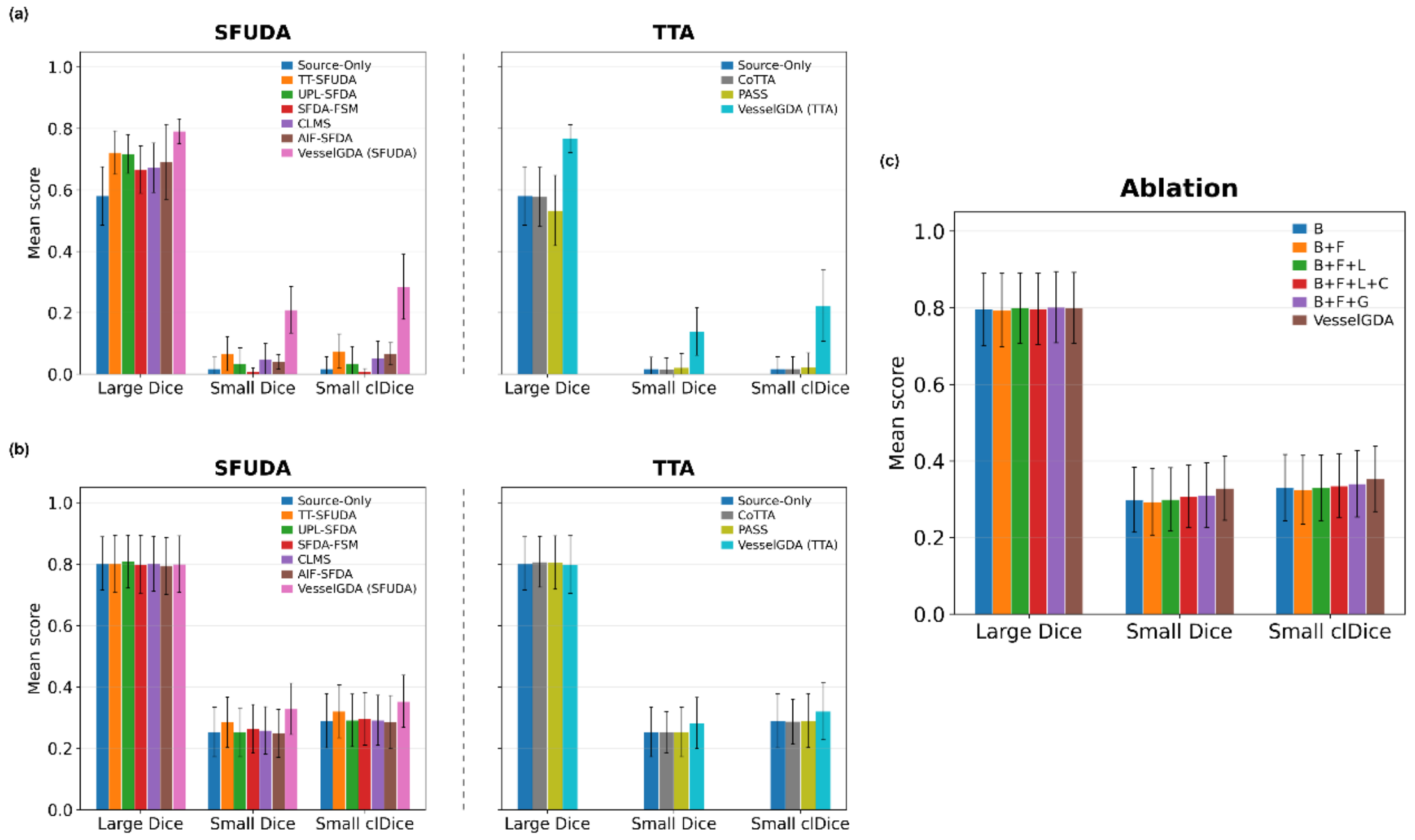